\pdfoutput=1

\documentclass[10pt,twocolumn,letterpaper]{article}

\usepackage[pagenumbers]{cvpr}      %

\usepackage{algorithm}
\usepackage{algpseudocode}  %
\usepackage{colortbl}  %

\usepackage{microtype}

\newcommand{\method}{PAT\xspace}

\definecolor{cvprblue}{rgb}{0.21,0.49,0.74}
\usepackage[pagebackref,breaklinks,colorlinks,allcolors=cvprblue]{hyperref}

\def\confName{CVPR}
\def\confYear{2027}

\title{\method: A Local Physical Agent That Teaches Its Own VLA}

\author{Juyi Lin$^{1*}$ \quad Siyuan Ma$^{2*}$ \quad Yu Qi$^{1}$ \quad Jingwu Luo$^{1}$ \quad Xiaomeng Yang$^{1}$\\
Chence Yang$^{3}$ \quad Sen Fang$^{4}$ \quad Geng Yuan$^{3}$ \quad Yanzhi Wang$^{1}$\\[2pt]
$^{1}$Northeastern University \quad $^{2}$The Chinese University of Hong Kong\\
$^{3}$University of Georgia \quad $^{4}$Rutgers University\\[4pt]
{\normalsize Project page: \url{https://lukelin-web.github.io/pat-website/}}
}
\AddToHook{env/abstract/before}{{\footnotetext{Equal contribution.}}}

\begin{document}
\twocolumn[{%
\renewcommand\twocolumn[1][]{#1}%
\maketitle
\begin{center}
\includegraphics[width=\textwidth]{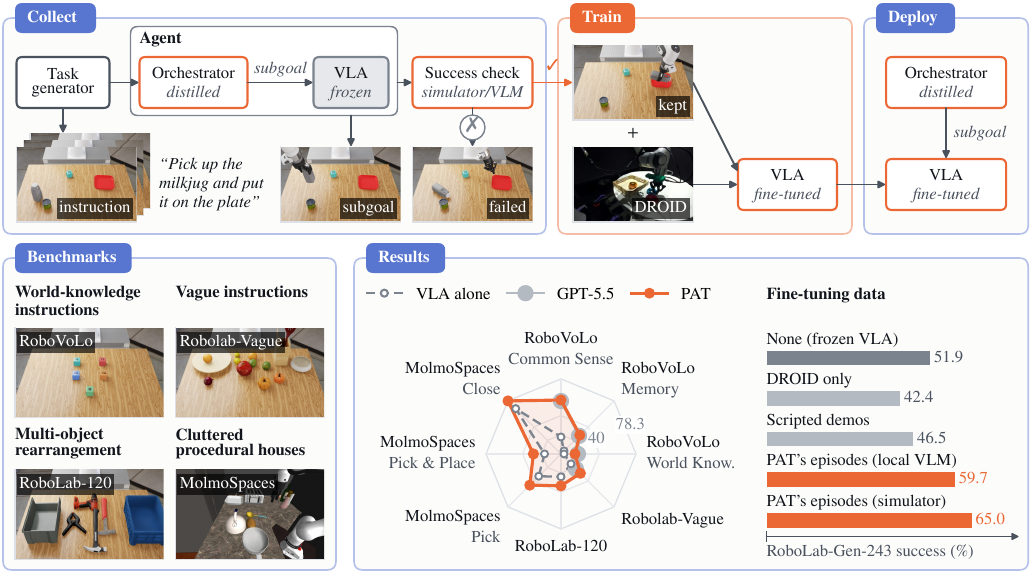}
\captionof{figure}{
\textbf{Overview of \method: the VLA is fine-tuned on its own successful episodes, with the distilled orchestrator's subgoals as instructions, and at deployment only the VLA's weights change.} In \emph{Collect}, the agent runs the frozen VLA on generated tasks, and the success check, the simulator's or a zero-shot local VLM's, keeps the successful episodes in which every action came from the VLA. Collection can instead run the VLA alone and label each kept episode with the first subgoal the orchestrator gives at its start. In \emph{Train}, the VLA is fine-tuned on them mixed with DROID; in \emph{Deploy}, the distilled orchestrator drives it. Orange marks what \method adds. The radar plots success where \method significantly outperforms $\pi_{0.5}$ alone in the RoboLab simulator and MolmoSpaces, the bars success on new generator tasks for each set of fine-tuning data. We use $\pi_{0.5}$ as the VLA and Qwen3.8-27B as the local VLM, which serves as the distilled orchestrator and can serve as the zero-shot success check.}
\label{fig:teaser}
\end{center}

}]
\begin{abstract}
Vision-language-action (VLA) models follow language commands across many scenes, yet struggle with vague or knowledge-intensive instructions, multi-step tasks and recovery.
A vision-language orchestrator that hands a VLA one subgoal at a time can follow such instructions, but the VLA is trained without it, and naively fine-tuning the VLA often lowers overall system success.
We present \method, a local physical agent that trains its VLA inside this hierarchy.
Specifically, executor self-bootstrapping teaches the VLA to carry out the orchestrator's subgoals, and orchestrator distillation trains a local vision-language model to serve as the orchestrator so that the agent needs no cloud API.
Across eight benchmarks in three simulators, \method significantly outperforms the VLA alone by up to 21.5\,pp.
With the same distilled orchestrator, self-bootstrapping significantly lifts the agent over its frozen VLA by 8.0--13.1\,pp on newly generated tasks, and by 7.8\,pp without simulator success signals.
A hierarchical agent can thus improve its VLA from its own successes without new expert demonstrations.
\end{abstract}

\section{Introduction}
\label{sec:intro}

Vision-language-action (VLA) models trained on diverse robot data carry out language commands in homes unseen during training~\cite{intelligence2025pi0_5}.
Yet a VLA alone remains brittle: its success drops under modest changes of the camera viewpoint or the robot's initial state~\cite{fei2025liberoplusindepthrobustnessanalysis}, vague instructions~\cite{yang2026robolabhighfidelitysimulationbenchmark} and scene changes during execution~\cite{zhang2026liberomaxrobotpoliciesadapt}.
Moreover, it recovers from few of its own failures~\cite{chen2026volo}.

\begin{figure}[t]
\centering
\includegraphics[width=\columnwidth]{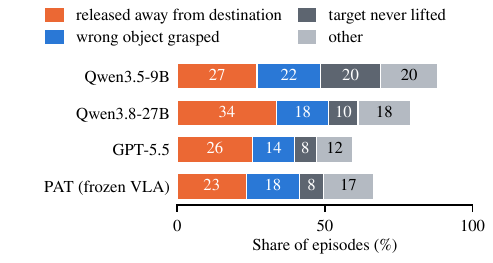}
\caption{\textbf{Releasing the target away from its destination is the most common failure under every orchestrator.} Failed RoboVoLo~\cite{chen2026volo} episodes as a share of all episodes, each in the first class it fits in legend order, for VoLo Full with the frozen $\pi_{0.5}$ under each orchestrator. Tasks in which the simulator cannot tell whether the grasped or placed object is the target are left out.}
\label{fig:failures}
\end{figure}

A promising paradigm pairs a pretrained VLA with a vision-language orchestrator that calls it~\cite{chen2026volo,galanti2026addressing,zhang2026harness,lei2026towards,wei2026stateskill}.
The orchestrator reads the scene, hands the VLA one subgoal at a time, judges when each is done and calls grasp or place tools when the VLA struggles.
Together, the orchestrator, the VLA executor and the tools form a hierarchical physical agent (Figure~\ref{fig:teaser}).
Most work improves the orchestrator, prompts or tools and freezes the VLA~\cite{chen2026volo,galanti2026addressing,zhang2026harness}.
Yet the VLA is trained without the orchestrator and first meets its subgoals at deployment.
We reproduce VoLo~\cite{chen2026volo}, one such agent, with all tools enabled (VoLo Full) on its RoboVoLo benchmark.
No tool ran in 77\% of the failed episodes across four orchestrators, the proprietary GPT-5.5 and three open models (Sec.~\ref{sec:supp_failures}).
Half of these failures occurred under a subgoal that names the right target and destination, and under each orchestrator the most common failure is releasing the target away from its destination (Figure~\ref{fig:failures}).
The two components are thus mismatched: the orchestrator left most failed episodes to the VLA without calling a tool, and the VLA failed under subgoals that were correct.
This mismatch motivates adapting the VLA to the orchestrator.

Adapting the VLA to the orchestrator raises two challenges.
First, the orchestrator must run locally.
Collecting the VLA's training data needs the orchestrator in thousands of episodes, and hierarchical agents typically call a proprietary orchestrator through a cloud API~\cite{chen2026volo,sukhija2026eximo}.
Every call adds cost and makes the robot depend on external services~\cite{galanti2026addressing,liu2026guavadistillingfrontiervlms,zhang2026worldactionagent}, and VoLo's success clearly drops when a zero-shot open 8B model replaces its proprietary one~\cite{chen2026volo}.
Second, the VLA must adapt to the local orchestrator's subgoals without losing steerability.
Naively fine-tuning the VLA often degrades overall system success~\cite{hu2026matters,lei2026towards}.
Hu et al.~\cite{hu2026matters} trace the drop to a loss of steerability, as the VLA fine-tuned on simulated demonstrations responds less reliably to the subgoals it is given.
Prior systems that keep the orchestrator at deployment train the executor on other executors' data~\cite{li2026practicemakespoliciesbootstrapping,lei2026towards} or by RL on their evaluation tasks~\cite{kong2026beyond}.
EXIMO~\cite{sukhija2026eximo}, which trains it on its own successes, drops the orchestrator and evaluates on its training tasks.

We introduce \method, a local physical agent that trains its orchestrator and VLA in two steps.
First, orchestrator distillation fine-tunes a local vision-language model (VLM) on a proprietary orchestrator's calls in its successes~\cite{liu2026guavadistillingfrontiervlms}, so collection and deployment run locally.
Second, executor self-bootstrapping has the agent run the frozen VLA under the distilled orchestrator on generated tasks and fine-tunes the VLA on the episodes it completes without any tool (Figure~\ref{fig:teaser}, top).
Unlike demonstrations, these episodes are the agent's own: every action is the VLA's, and its instruction is the orchestrator's subgoal it carried out, the input the VLA also receives at deployment.
Collection can instead run the VLA alone and label each successful episode with the first subgoal the orchestrator gives at its start.
Language models likewise fine-tune on their own outputs that a checker or judge accepted~\cite{zelikman2022starbootstrappingreasoningreasoning,guo2025deepseek}, but for robot policies, filtered behavior cloning on their own successes gives mixed results~\cite{ye2026self,mirchandani2024so,xiao2026self}.
In \method, self-bootstrapping improves the VLA without demonstrations or a value function.
A zero-shot local VLM can judge success in place of the simulator.

In Isaac Sim, MuJoCo and SAPIEN, \method significantly outperforms the VLA alone by up to 21.5\,pp on vague and knowledge-intensive instructions, household tasks, perturbed scenes and scenes that change during execution (Table~\ref{tab:volo}).
The orchestrator, distilled once in Isaac Sim, carries over to MuJoCo, a second robot and two more VLAs.
It is significantly ahead of its zero-shot counterpart in Isaac Sim and MuJoCo and on LADDER's two WidowX suites (Tables~\ref{tab:volo} and~\ref{tab:ladder_widowx}).
With the same distilled orchestrator, self-bootstrapping significantly lifts the agent over its frozen VLA by 8.0--13.1\,pp on newly generated tasks (Tables~\ref{tab:ablation} and~\ref{tab:ablation_729}), and by 7.8\,pp when the zero-shot VLM selects the episodes.
On RoboLab-120, the full 120-task suite of the RoboLab benchmark~\cite{yang2026robolabhighfidelitysimulationbenchmark}, self-bootstrapping also boosts overall agent success from 26.4\% to 33.3\% (Table~\ref{tab:volo}).

Our contributions are threefold:
\begin{itemize}
\item \textbf{A local, self-bootstrapping hierarchical agent.} We propose \method, which first distills its orchestrator into a local VLM that transfers across simulators, robots and VLAs, and then fine-tunes its VLA on this VLA's successful episodes. \method keeps the orchestrator at deployment, where it helps on vague and knowledge-intensive instructions. All of the VLA's new training data are its own episodes, with the orchestrator's subgoals as instructions, and the fine-tuned VLA improves success over the frozen one on benchmarks held out from collection.
\item \textbf{Episode selection without a simulator verdict.} In \method, a zero-shot local VLM can choose which episodes to keep, using the task instruction and the episode's first and last images, and the VLA trained on its choice significantly outperforms the frozen one on newly generated tasks.
\item \textbf{Empirical insights into adapting VLAs within a hierarchical agent.} Fine-tuning on the VLA's own successful episodes improves the agent, significantly on RoboLab-120. It also significantly outperforms fine-tuning on only the VLA's original data, on scripted demonstrations of the same tasks under the same subgoals, on the whole collection with outcome or advantage labels, and on the VLA's own successes collected without the orchestrator, with the task instruction in place of the subgoals.
\end{itemize}

\section{Related Work}
\label{sec:related}

\paragraph{Orchestrated VLA systems.}
A common recipe for long-horizon manipulation pairs a vision-language orchestrator with a pretrained VLA as a callable executor, plus perception and geometric primitives~\cite{chen2026volo,galanti2026addressing,zhang2026harness,lei2026towards,wei2026stateskill}.
VoLo~\cite{chen2026volo} has the orchestrator hand $\pi_{0.5}$~\cite{intelligence2025pi0_5} one subgoal at a time, monitor it and call grasp and place tools.
On its RoboVoLo benchmark it outperforms the code-as-policy baseline CaP-X~\cite{fu2026cap} and the task-and-motion-planning baseline TiPToP~\cite{shen2026tiptop}.
Later work improves the orchestrator, the prompt or the tools: frontier models explore tasks and store memory or skills~\cite{zhang2026harness,wei2026stateskill}, a small open agent is distilled from frontier-model decisions~\cite{liu2026guavadistillingfrontiervlms,li2026roboharnessk1,zhang2026worldactionagent} or trained on frontier-model traces and its own~\cite{gao2026self}, or a local planner is trained with RL~\cite{si2026fewer}.
Guava~\cite{liu2026guavadistillingfrontiervlms} moves the arm through hand-written motion tools, leaving the pairing of a distilled orchestrator with a learned VLA unexplored.
In this line the VLA executor stays frozen or is retrained per benchmark~\cite{lei2026towards}.

\paragraph{Training the executor.}
Hu et al.~\cite{hu2026matters} find that a VLA post-trained on simulated demonstrations from the evaluation environment performs worst of their VLAs inside the hierarchy, and that a VLA fine-tuned on a single instruction loses much of its hierarchical success.
After plain supervised fine-tuning, $\pi_{0.5}$ performs worse under an orchestrator than alone unless the post-training is aligned with the orchestrator's calls~\cite{lei2026towards}.
EXIMO~\cite{sukhija2026eximo} has a proprietary orchestrator drive a proprietary VLA, keeps the episodes that the simulator's ground truth judges successful and fine-tunes the VLA on them, labeled with the task instruction.
It leaves judging with a vision-language model to future work.
The orchestrator serves only to collect data: the fine-tuned VLA is deployed without it and evaluated on its training tasks, which leaves open whether such training improves a system that keeps its orchestrator or transfers to new tasks.
Other work trains the executor on segments from primitives and demonstrations warped to the new scene~\cite{li2026practicemakespoliciesbootstrapping} or with RL under orchestrator subgoals~\cite{kong2026beyond}.
Concurrent systems keep the orchestrator and retrain $\pi_{0.5}$ or their substep policies per task or skill, evaluating on the tasks encountered during collection~\cite{zhang2026co,liu2026mobiagent}.
ARC~\cite{puthumanaillam2026arc} fine-tunes $\pi_{0.5}$ on existing demonstrations annotated with reasoning traces by frontier models.
Without an orchestrator, policies learn from data they produce~\cite{intelligence2025pi06,garg2026finetuningvlasselfdemonstratedgenerative,ye2026self,xiao2026self}.SOAR~\cite{zhou2024autonomousimprovementinstructionfollowing} and SILVR~\cite{luo2026selfimproving} select self-collected episodes with a vision-language model, for a goal-conditioned policy and a video planner.
SOAR's judge accepts many failed episodes, and a language-conditioned policy trained on its selection improves far less; SILVR's judges are proprietary models.
SOAR tests only on seen tasks; SILVR tests other tasks only as sequences of previously practiced skills.
Simulation generates tasks for evaluation~\cite{yang2026robolabhighfidelitysimulationbenchmark}.
Orchestrated systems training the executor use other executors' data or RL, or retrain it per task or skill.

\section{Method}
\label{sec:method}

\subsection{Orchestrated System}
\label{sec:method_system}

To build \method we train both layers of an orchestrated system: we distill the orchestrator and self-bootstrap the executor.
We build our code on VoLo~\cite{chen2026volo} and use its Full configuration (VoLo Full), with the orchestrator, the VLA executor and the grasp and place tools all enabled.
VoLo keeps the released $\pi_{0.5}$-DROID frozen and calls a proprietary orchestrator through a cloud API.
\method instead runs a $\pi_{0.5}$ trained on its self-generated episodes (Sec.~\ref{sec:method_bootstrap}) and a locally served orchestrator.
The orchestrator is a vision-language model that reads the camera images and the task instruction, plans a sequence of subgoals and hands the executor one subgoal sentence at a time.
The executor is $\pi_{0.5}$-DROID~\cite{intelligence2025pi0_5,khazatsky2024droid}, which maps this sentence, two camera images and its proprioception to joint-position actions.
The orchestrator monitors execution, judges whether the subgoal is complete and issues the next one.
When it judges that $\pi_{0.5}$ holds an object other than the subgoal's target, or takes the target to another destination, it can call a grasp or place tool that executes that segment in place of $\pi_{0.5}$.
The tools run segmentation, pointing, grasp generation and motion planning.

We distill the orchestrator once, following Guava~\cite{liu2026guavadistillingfrontiervlms}.
GPT-5.5 runs VoLo Full on 33 Robolab-Vague tasks, and its calls in its successes, including those where we drop or move objects mid-episode, fine-tune Qwen3.8-27B (Sec.~\ref{sec:supp_protocol}).

The two layers transfer differently.
The orchestrator decomposes tasks, tracks progress and decides on retries; the VLA outputs actions for one embodiment, and each embodiment has its own VLA weights.
Distilled once on Robolab-Vague, the orchestrator runs unchanged on RoboVoLo, not used for distillation, and, with a different robot and VLA, on LADDER's WidowX suites (Sec.~\ref{sec:supp_ladder_widowx}).
Self-bootstrapping thus trains only the VLA, leaving the orchestrator in place.

\subsection{Executor Self-Bootstrapping}
\label{sec:method_bootstrap}

\begin{table*}[t]
\centering
\caption{\textbf{\method significantly outperforms $\pi_{0.5}$ alone on every benchmark and leads the open-source rows.} Success rate (\%). \emph{Same protocol}: our runs; $\dagger$: reported~\cite{chen2026volo,kim2026molmospaceslargescaleopenecosystem,yang2026robolabhighfidelitysimulationbenchmark,petkov2026ladderlonghorizonrobotmanipulation,fei2025liberoplusindepthrobustnessanalysis,zhang2026liberomaxrobotpoliciesadapt,zhang2026worldactionmodelsgeneralize,kim2026rldx}. \emph{Overall} pools the four RoboVoLo suites; \emph{All} counts every task, on Robolab-Vague the orchestrator's distillation tasks included, and \emph{Unseen} leaves those out; \emph{Average} weighs MolmoSpaces' four tasks equally. The orchestrator is in domain on the left four benchmarks. Bold, underline: best, second best of the open-source rows per column; --: not reported.}
\label{tab:volo}
\footnotesize
\setlength{\tabcolsep}{2.1pt}
\begin{tabular}{lcccccccccc}
\toprule
& \multicolumn{1}{c}{RoboVoLo} & \multicolumn{2}{c}{Robolab-Vague} & \multicolumn{1}{c}{RoboLab-120} & \multicolumn{1}{c}{LADDER} & \multicolumn{1}{c}{MolmoSpaces} & \multicolumn{1}{c}{LIBERO-Plus} & \multicolumn{2}{c}{LIBERO-MAX Lite} & \multicolumn{1}{c}{DOMINO} \\
\cmidrule(lr){2-2}\cmidrule(lr){3-4}\cmidrule(lr){5-5}\cmidrule(lr){6-6}\cmidrule(lr){7-7}\cmidrule(lr){8-8}\cmidrule(lr){9-10}\cmidrule(lr){11-11}
System & Overall & All & Unseen & Default & RoboLab-Long & Average & All & Base & Dynamic & All \\
\midrule
\multicolumn{11}{l}{\textit{Closed-source}} \\
CaP-X single$^\dagger$ & 9.8 & 14.4 & -- & -- & 20.7 & -- & -- & -- & -- & -- \\
TiPToP$^\dagger$ & 12.6 & 18.9 & -- & -- & 17.3 & -- & -- & -- & -- & -- \\
Claude Opus 4.6$^\dagger$ & 41.8 & 31.9 & -- & -- & -- & -- & -- & -- & -- & -- \\
VoLo$^\dagger$ & -- & -- & -- & 28.3 & 29.0 & -- & -- & -- & -- & -- \\
GPT-5.5 & 36.8 & 21.9 & 18.8 & -- & -- & -- & -- & -- & -- & -- \\
\midrule
\multicolumn{11}{l}{\textit{Reported}} \\
$\pi_{0.5}$ alone$^\dagger$ & 12.6 & 16.9 & -- & 28.0 & 19.6 & 34.5 & 85.7 & 79.3 & 65.1 & -- \\
$\pi_{0}$-FAST~\cite{pertsch2025fastefficientactiontokenization}$^\dagger$ & 4.6 & 10.0 & -- & 15.5 & -- & 20.7 & 61.6 & -- & -- & -- \\
MolmoBot~\cite{deshpande2026molmob0t}$^\dagger$ & 9.3 & 11.5 & -- & -- & -- & -- & -- & -- & -- & -- \\
MolmoAct2~\cite{fang2026molmoact2}$^\dagger$ & 3.8 & 5.3 & -- & -- & -- & 38.6 & -- & 79.5 & \underline{68.5} & -- \\
DreamZero~\cite{ye2026world}$^\dagger$ & 8.8 & 18.6 & -- & 25.7 & -- & -- & -- & -- & -- & -- \\
GR00T N1.6~\cite{bjorck2025gr00t}$^\dagger$ & -- & -- & -- & 7.3 & -- & -- & 72.6 & -- & -- & -- \\
OpenVLA-OFT~\cite{kim2025fine}$^\dagger$ & -- & -- & -- & -- & -- & -- & 69.6 & 64.3 & 45.0 & -- \\
Cosmos Policy~\cite{kim2026cosmos}$^\dagger$ & -- & -- & -- & -- & -- & -- & 82.2 & 76.1 & 58.6 & -- \\
X-VLA~\cite{zheng2026x}$^\dagger$ & -- & -- & -- & -- & -- & -- & 71.4 & 62.0 & 39.4 & -- \\
\midrule
\multicolumn{11}{l}{\textit{Same protocol}} \\
$\pi_{0.5}$ alone & 12.4 & 14.7 & 13.0 & 23.9 & 18.5 & 34.4 & 85.0 & 79.3 & 65.5 & \underline{13.2} \\
EXIMO-style $\pi_{0.5}$ & 16.9 & 20.0 & 16.9 & \underline{28.9} & 20.5 & \underline{42.9} & \textbf{86.7} & \underline{81.3} & 67.9 & -- \\
Qwen3.8-27B & 18.8 & 10.6 & 10.7 & 10.8 & 11.6 & 33.1 & 74.7 & 72.0 & 55.5 & 13.0 \\
\rowcolor[HTML]{FDF0EB}PAT (frozen VLA) & \underline{31.0} & \underline{25.0} & \underline{18.8} & 26.4 & \underline{26.1} & 36.2 & 85.4 & 80.3 & 66.1 & 12.8 \\
\rowcolor[HTML]{FDF0EB}PAT & \textbf{33.9} & \textbf{28.6} & \textbf{23.4} & \textbf{33.3} & \textbf{27.3} & \textbf{43.2} & \underline{86.2} & \textbf{82.0} & \textbf{69.8} & \textbf{14.5} \\
\bottomrule
\end{tabular}
\end{table*}

Self-bootstrapping means fine-tuning the VLA on the episodes the agent itself completes, with no demonstrations.
\method runs one round of it (Algorithm~\ref{alg:round}).

\paragraph{Task generator.}
The generator works on RoboLab's Franka tabletop~\cite{yang2026robolabhighfidelitysimulationbenchmark}.
Each task has one target object, one container and one relation, plus distractors.
The generator draws the object and the container from an asset pool, places them with RoboLab's placement solver, and sets the relation from the container's geometry: \emph{in} for a container with a concave opening, \emph{on} for one with a flat top.
The catalog asset pool takes every asset of RoboLab's object catalog whose geometry makes it an object or a container.
The generator rejects any scene whose object set or (object, container, relation) combination is that of a task in RoboLab's benchmarks or RoboVoLo.
A random seed determines a task set.

\paragraph{Collection and kept episodes.}
The agent runs the frozen $\pi_{0.5}$ for several episodes on each generated task.
Each start randomly shifts and rotates the target object, and the instruction is the task's default wording.
At every step $t$ of an episode $\tau$ we record the two images and the proprioception $\pi_{0.5}$ receives, $o_t$, the subgoal the orchestrator hands it, $\ell_t$, the executed action $a_t$ and its source $c_t$: $\pi_{0.5}$, a tool, or a hold while the orchestrator replies.
With $y(\tau)$ the episode's success label, we keep
\begin{equation}
\mathcal{D}_{\mathrm{self}}=\bigcup_{\substack{\tau:\ y(\tau)=1,\\ \text{no tool in }\tau}}\{(o_t,\ell_t,a_t): c_t=\pi_{0.5}\}.
\label{eq:kept}
\end{equation}
We drop every episode in which a tool ran: the orchestrator calls a tool only once it judges that $\pi_{0.5}$ has grasped the wrong object or is heading for the wrong destination, and the $\pi_{0.5}$ steps that led there would otherwise be kept.
Every kept action is $\pi_{0.5}$'s own, and $\ell_t$ is the sentence it receives at deployment.
\method takes $y(\tau)$ from the simulator; on the generated tasks, a zero-shot local VLM can instead supply it from the task instruction and the first and last camera images, as Qwen3.8-27B does in Table~\ref{tab:ablation}.
A generated task moves one object, and in every kept episode the orchestrator issued a single subgoal that names objects by appearance, its rewording of the instruction: \emph{Put the orange on the container} becomes \emph{Place the yellow-orange fruit on the grey container}.
At deployment, the orchestrator likewise hands $\pi_{0.5}$ one such subgoal for each object a task moves.
Collection can also run $\pi_{0.5}$ alone on the task instruction and label each kept episode with the first subgoal the orchestrator gives at its start, calling the orchestrator once per kept episode (Table~\ref{tab:ablation}).

\paragraph{Training.}
We fully fine-tune $\pi_{0.5}$ from $\pi_{0.5}$-DROID with openpi's loss $\mathcal{L}$ (hyperparameters in Sec.~\ref{sec:supp_protocol}), minimizing $\tfrac12\mathbb{E}_{\mathcal{D}_{\mathrm{self}}}[\mathcal{L}(\theta)]+\tfrac12\mathbb{E}_{\mathcal{D}_{\mathrm{DROID}}}[\mathcal{L}(\theta)]$: each batch is half kept and half DROID frames (frame counts and training steps in Table~\ref{tab:data}).
The DROID term replays $\pi_{0.5}$'s training data, the experience replay of continual learning.

\paragraph{Deployment.}
The fine-tuned $\pi_{0.5}$ replaces the frozen one in VoLo Full.
The orchestrator, prompts, perception and tools stay unchanged; we add no orchestrator call or model.

\paragraph{Other simulators.}
In each of MolmoSpaces, LIBERO and DOMINO~\cite{fang2026generalizableroboticmanipulationdynamic}, we run one round under the same distilled orchestrator, starting from the $\pi_{0.5}$ weights evaluated there, and \method is VoLo Full with this orchestrator and that round's $\pi_{0.5}$.
These rounds collect on the benchmark's tasks in houses, perturbations or seeds outside its evaluation set, and fill the other half of each batch with the data their starting weights were fine-tuned on (Sec.~\ref{sec:supp_protocol}).

\subsection{Advantages}
\label{sec:method_advantages}

First, the orchestrator stays at deployment and only the VLA weights change, so self-bootstrapping improves the deployed system and we compare it against the frozen VLA on the same tasks.
Second, the new training data are only the VLA's own episodes, whose instructions are the orchestrator's subgoals, with no new demonstrations and no data from another executor, and training is openpi's supervised fine-tuning with no policy-gradient update.
Third, besides the agent's own log of which actions came from the VLA, keeping an episode needs only the per-episode success label $y$ of Eq.~\ref{eq:kept}, which a zero-shot vision-language model can supply in place of the simulator, with no value function or reward model.
Fourth, we train a single self-bootstrapped $\pi_{0.5}$ on generated tasks and deploy it without further training on the RoboLab simulator benchmarks and LADDER's RoboLab-Long~\cite{petkov2026ladderlonghorizonrobotmanipulation}, benchmarks held out from collection.

\section{Experiments}
\label{sec:experiments}

\subsection{Setup}
\label{sec:exp_setup}

\paragraph{Benchmarks and protocol.}
RoboVoLo adds 126 tasks to RoboLab~\cite{yang2026robolabhighfidelitysimulationbenchmark} in four suites whose instructions must be interpreted before execution~\cite{chen2026volo}.
Robolab-Vague rewrites the instructions of RoboLab's 120 tasks vaguely, 33 used for distillation; RoboLab-120 keeps their default instructions.
We call RoboVoLo, Robolab-Vague and RoboLab-120 the RoboLab simulator benchmarks.
LADDER~\cite{petkov2026ladderlonghorizonrobotmanipulation} chains several steps per task in its RoboLab-Long suite and in two WidowX suites, SimplerEnv-Long and RobotArena-$\infty$-Long.
MolmoSpaces~\cite{kim2026molmospaceslargescaleopenecosystem} evaluates Pick, Pick \& Place, Open and Close in houses.
LIBERO-Plus~\cite{fei2025liberoplusindepthrobustnessanalysis} perturbs the tasks of LIBERO~\cite{liu2023liberobenchmarkingknowledgetransfer} along seven dimensions.
LIBERO-MAX Lite~\cite{zhang2026liberomaxrobotpoliciesadapt} runs each task in a Base track and a Dynamic track with one mid-execution scene change.
DOMINO~\cite{fang2026generalizableroboticmanipulationdynamic} moves the target object during execution in its bimanual tasks.
RoboLab-Gen-243 and RoboLab-Gen-729 come from the task generator of Sec.~\ref{sec:method_bootstrap}, with seeds that no evaluated $\pi_{0.5}$ saw in training.
Their objects and containers come from the \emph{feasible asset pool}: those with which the frozen $\pi_{0.5}$ repeatedly succeeded on RoboVoLo and Robolab-Vague (Sec.~\ref{sec:supp_protocol}).
Public benchmarks keep their official tasks, episode limits and success checks (simulators and protocols in Table~\ref{tab:protocol}).
We call a difference significant if a two-sided test gives $p<0.05$, and say a system outperforms another if its success rate is higher and significantly outperforms it if the difference is also significant (tests in Sec.~\ref{sec:supp_protocol}).

\paragraph{Systems.}
\emph{$\pi_{0.5}$ alone} gives the task instruction directly to the VLA.
We fine-tune the EXIMO-style $\pi_{0.5}$~\cite{sukhija2026eximo} on kept episodes, in RoboLab those of the feasible asset pool, each labeled with its task instruction; at deployment it also gets the task instruction directly.
All other systems run VoLo Full and differ in orchestrator and VLA weights.
\method is VoLo Full with the distilled Qwen3.8-27B orchestrator and the self-bootstrapped $\pi_{0.5}$ (Sec.~\ref{sec:method_bootstrap}): on the RoboLab simulator benchmarks and RoboLab-Long the \emph{RoboLab-bootstrapped} one, with episodes from generated tasks that draw on the catalog asset pool, and on each other benchmark of Table~\ref{tab:volo} the $\pi_{0.5}$ of its simulator's round.
Table~\ref{tab:ablation_recipe} ablates the \emph{feasible-pool $\pi_{0.5}$}, self-bootstrapped with \method's recipe on the feasible asset pool.
\emph{\method (frozen VLA)} keeps the distilled orchestrator and runs the frozen VLA, $\pi_{0.5}$ unless its table names another.
A row named by a vision-language model runs it zero-shot as the orchestrator, also with the frozen VLA.
Three reported rows of Table~\ref{tab:volo} combine two sources (Appendix~\ref{sec:supp_reported}).

\paragraph{Variants.}
\method's $\pi_{0.5}$ is fine-tuned on batches that are half frames of kept simulation episodes and half DROID frames; each variant changes this training data.
Four variants follow prior work: one on demonstrations~\cite{hu2026matters,li2026practicemakespoliciesbootstrapping,lei2026towards}, here scripted; two on the whole collection with RECAP's outcome or advantage indicator~\cite{intelligence2025pi06}, the \emph{outcome-} and \emph{advantage-conditioned} $\pi_{0.5}$ (Sec.~\ref{sec:supp_protocol}); and one on $\pi_{0.5}$'s own successes~\cite{ye2026self,mirchandani2024so}, labeled with the task instruction, the $\pi_{0.5}$ \emph{collected without the orchestrator}.
The \emph{DROID-only} $\pi_{0.5}$ is fine-tuned like \method's $\pi_{0.5}$ on DROID frames only.

\subsection{End-to-End Performance and Generalization}
\label{sec:exp_end_to_end}
\begin{table}[t]
\centering
\caption{\textbf{Zero-shot cross-embodiment and cross-policy transfer: Distilled on Franka with $\pi_{0.5}$, our orchestrator transfers without retraining to WidowX and a Bridge VLA, outperforming all open-source baselines across both suites.} Success rate (\%) on LADDER's WidowX suites~\cite{petkov2026ladderlonghorizonrobotmanipulation}, built on SimplerEnv~\cite{li2024evaluatingrealworldrobotmanipulation} and RobotArena-$\infty$~\cite{jangir2026robotarenainftyscalablerobot}. Every row with a VLA runs LADDER's \emph{Bridge policy}, trained on BridgeData V2~\cite{walke2024bridgedatav2datasetrobot}. \emph{Periodic trigger} and \emph{Proprioceptive trigger}, LADDER's orchestrators, move to the next subgoal after a fixed number of steps or when the gripper opens after a sustained close, with no completion check. $\dagger$: from the LADDER leaderboard. Bold, underline: best, second best of the open-source rows per column.}
\label{tab:ladder_widowx}
\footnotesize
\setlength{\tabcolsep}{4pt}
\begin{tabular}{lcc}
\toprule
& \multicolumn{2}{c}{LADDER} \\
\cmidrule(lr){2-3}
System & SimplerEnv-Long & RobotArena-$\infty$-Long \\
\midrule
\multicolumn{3}{l}{\textit{Closed-source (Gemini 3.7 Flash)}} \\
Periodic trigger$^\dagger$ & 17.4 & 15.2 \\
Proprioceptive trigger$^\dagger$ & 21.5 & 16.2 \\
CaP-X single$^\dagger$ & 28.7 & 16.2 \\
TiPToP$^\dagger$ & 6.7 & 11.2 \\
\midrule
\multicolumn{3}{l}{\textit{Reported}} \\
Bridge policy alone$^\dagger$ & 8.7 & \underline{10.9} \\
\midrule
\multicolumn{3}{l}{\textit{Same protocol}} \\
Bridge policy alone & \underline{8.9} & 7.4 \\
Qwen3.8-27B & 8.7 & 4.5 \\
\rowcolor[HTML]{FDF0EB}PAT (frozen VLA) & \textbf{23.1} & \textbf{16.8} \\
\bottomrule
\end{tabular}
\end{table}

\method significantly outperforms $\pi_{0.5}$ alone on every benchmark in Table~\ref{tab:volo}, Robolab-Vague's tasks unused for distillation included, by a slight margin on LIBERO-Plus.
Its lead is largest where the instruction must be interpreted: on RoboVoLo it raises success from 12.4\% to 33.9\%.
It also achieves significantly higher success rates than the EXIMO-style $\pi_{0.5}$ on RoboVoLo and Robolab-Vague, and higher ones on RoboLab-120, RoboLab-Long, MolmoSpaces and LIBERO-MAX Lite.
The feasible-pool $\pi_{0.5}$ trains on the same kept episodes as the EXIMO-style $\pi_{0.5}$. Under the distilled orchestrator, it also significantly outperforms the EXIMO-style $\pi_{0.5}$ on RoboVoLo, Robolab-Vague, RoboLab-Long and MolmoSpaces' Pick and Pick \& Place (32.8\% against 16.9\% on RoboVoLo; Table~\ref{tab:ablation_further}).
\method keeps the orchestrator, which pays off where the instruction must be interpreted: it performs significantly better than its own self-bootstrapped $\pi_{0.5}$ run alone on RoboVoLo and Robolab-Vague (33.9\% against 14.3\% on the former; Table~\ref{tab:ablation_further}).

Distilled only in RoboLab with $\pi_{0.5}$, the orchestrator carries over to MuJoCo, SAPIEN and Genesis, a second robot and two more VLAs: LADDER's Bridge policy and Cosmos3-Nano-Policy~\cite{agarwal2026cosmos}.
With the frozen VLA, it performs significantly better than its zero-shot counterpart on the RoboLab simulator benchmarks, RoboLab-Long, every MuJoCo benchmark in Table~\ref{tab:volo}, and both WidowX suites, where it significantly outperforms TiPToP (Table~\ref{tab:ladder_widowx}).
On the same benchmarks it outperforms the VLA alone, significantly on RoboVoLo, Robolab-Vague, RoboLab-Long, LIBERO-Plus and both WidowX suites.
With a frozen Cosmos3-Nano-Policy, it achieves significantly higher success rates than that policy alone on MolmoSpaces' Pick (73.5\% against 68.5\%) and Close (Table~\ref{tab:molmo_cosmos3}).
Distilling the orchestrator also on the episodes where we drop or move objects mid-episode helps: with the frozen VLA, it outperforms one distilled without them (31.0\% against 28.0\% on RoboVoLo; Sec.~\ref{sec:supp_scale}).

With zero-shot Qwen3.8-27B, which collected no training episodes, \method's $\pi_{0.5}$ significantly improves upon the frozen one on RoboLab-Gen-243 (62.1\% against 18.1\%; Sec.~\ref{sec:supp_orch}).

\subsection{Dissecting the Self-Bootstrapping Pipeline}
\label{sec:exp_pipeline}
\begin{table*}[t]
\centering
\caption{\textbf{In every column, the best $\pi_{0.5}$ is fine-tuned on its own successful episodes labeled with the orchestrator's subgoals. \method's $\pi_{0.5}$, collected under the orchestrator, has the most successes with every action from $\pi_{0.5}$ (\emph{$\pi_{0.5}$ only}).} Success rate (\%); each variant changes \method's training data; \emph{VoLo Full} runs the distilled orchestrator. \emph{Scripted demonstrations}: from a scripted expert given ground-truth targets; \emph{shared starts}: only demonstrations whose start also has one of \method's kept episodes, with tasks sampled during fine-tuning in proportion to those episodes' frames; \emph{subgoal labels}: the episodes of \emph{Collected without the orchestrator}, each relabeled with the first subgoal the orchestrator gives at that episode's start; \emph{Kept by Qwen3.8-27B}: the zero-shot Qwen3.8-27B, not the simulator, judges which episodes succeed; \emph{Combined} counts the three benchmarks' episodes together. Bold, underline: best, second best, the frozen and DROID-only $\pi_{0.5}$ aside; --: not reported.}
\label{tab:ablation}
\footnotesize
\setlength{\tabcolsep}{4pt}
\begin{tabular}{lccccccc}
\toprule
& \multicolumn{2}{c}{\begin{tabular}[b]{@{}c@{}}VoLo Full,\\RoboLab-Gen-243\end{tabular}} & \multicolumn{1}{c}{No orchestrator} & \multicolumn{4}{c}{\begin{tabular}[b]{@{}c@{}}VoLo Full,\\three episodes per task\end{tabular}} \\
\cmidrule(lr){2-3}\cmidrule(lr){4-4}\cmidrule(lr){5-8}
VLA & Success & $\pi_{0.5}$ only & \begin{tabular}[b]{@{}c@{}}RoboLab-\\120\end{tabular} & RoboVoLo & \begin{tabular}[b]{@{}c@{}}Robolab-\\Vague\end{tabular} & \begin{tabular}[b]{@{}c@{}}RoboLab-\\120\end{tabular} & Combined \\
\midrule
Frozen $\pi_{0.5}$ & 51.9 & 44.9 & 23.9 & 31.0 & 25.0 & 26.4 & 27.5 \\
DROID only & 42.4 & 34.6 & 20.3 & -- & -- & -- & -- \\
\midrule
Outcome-conditioned & 55.1 & 42.8 & 20.8 & -- & -- & -- & -- \\
Advantage-conditioned & 59.3 & 51.0 & 20.8 & 25.9 & 26.4 & 25.8 & 26.0 \\
Scripted demonstrations & 46.5 & 40.3 & 14.4 & -- & -- & -- & -- \\
Scripted demonstrations, shared starts & 46.5 & 41.6 & 14.7 & -- & -- & -- & -- \\
Collected without the orchestrator & 62.6 & 49.4 & 26.4 & \underline{33.1} & \underline{29.4} & 33.1 & 31.9 \\
\rowcolor[HTML]{FDF0EB}Kept by Qwen3.8-27B & 59.7 & \underline{51.4} & 26.7 & -- & -- & -- & -- \\
\rowcolor[HTML]{FDF0EB}Collected without the orchestrator, subgoal labels & \underline{63.0} & 44.9 & \textbf{32.8} & 29.9 & \textbf{31.9} & \textbf{35.3} & \textbf{32.3} \\
\rowcolor[HTML]{FDF0EB}\method's $\pi_{0.5}$ & \textbf{65.0} & \textbf{55.6} & \underline{31.9} & \textbf{33.9} & 28.6 & \underline{33.3} & \underline{32.0} \\
\bottomrule
\end{tabular}
\end{table*}

\begin{figure}[t]
\centering
\includegraphics[width=\columnwidth]{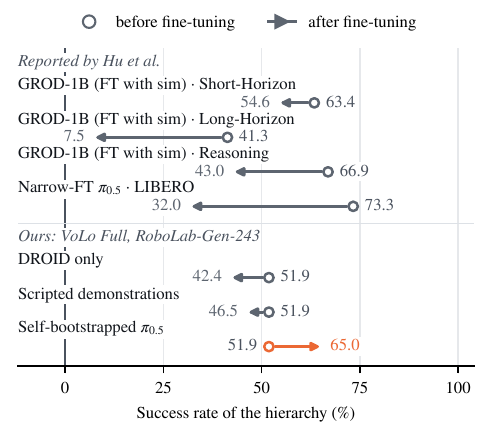}
\caption{\textbf{Naively fine-tuning the VLA often degrades overall system success~\cite{hu2026matters}; \method improves it on RoboLab-Gen-243.} Only the VLA changes from the hollow dot to the arrowhead. \emph{GROD-1B (FT with sim)}~\cite{hu2026matters} is post-trained on demonstrations from its MuJoCo~\cite{todorov2012mujoco} evaluation environment. \emph{Narrow-FT $\pi_{0.5}$} is fine-tuned on one instruction, under a Qwen3-VL orchestrator on LIBERO's reasoning tasks.}
\label{fig:refinetune}
\end{figure}

\paragraph{Against the frozen VLA.}
\method's $\pi_{0.5}$ outperforms both the frozen $\pi_{0.5}$ and a $\pi_{0.5}$ fine-tuned for as many steps without the kept episodes.
In VoLo Full on RoboLab-Gen-243, \method's $\pi_{0.5}$ achieves a significantly higher success rate than both the frozen $\pi_{0.5}$ (65.0\% against 51.9\%) and the DROID-only one (Figure~\ref{fig:refinetune}), and it does so without the orchestrator on RoboLab-120 (Table~\ref{tab:ablation}).
With the same distilled orchestrator, \method outperforms \method (frozen VLA) on every benchmark in Table~\ref{tab:volo}. It does so significantly on the RoboLab simulator benchmarks combined, MolmoSpaces, LIBERO-MAX Lite's Dynamic track, DOMINO and, by a slight margin, LIBERO-Plus (Tables~\ref{tab:volo} and~\ref{tab:ablation}).
With ten episodes per task on RoboLab-120, it significantly outperforms \method (frozen VLA), raising success from 26.3\% to 32.9\%.
\method's gain over \method (frozen VLA) comes from its kept episodes: fine-tuned for as many steps without them, $\pi_{0.5}$ falls below the frozen one.
On RoboLab-Gen-243, \method (frozen VLA) performs significantly better than the agent with the DROID-only $\pi_{0.5}$ (Figure~\ref{fig:refinetune} and Table~\ref{tab:ablation}).
On MolmoSpaces' Average, \method and \method (frozen VLA) significantly outperform that agent (43.2\% for \method against 31.3\%; Table~\ref{tab:molmo_tasks}).
On LIBERO-Plus, both significantly outperform an agent whose $\pi_{0.5}$ trains for as many steps as \method's but on only LIBERO's training set (86.2\% for \method against 83.6\%), and \method does so on LIBERO-MAX Lite's Dynamic track (Tables~\ref{tab:volo} and~\ref{tab:ablation_further}).

\paragraph{Episode source, labels and selection.}
\method's training episodes are $\pi_{0.5}$'s own and labeled with the orchestrator's subgoals, and on RoboLab-120 without the orchestrator each of these choices significantly outperforms its alternative.
\method's $\pi_{0.5}$ significantly outperforms fine-tuning on scripted demonstrations with the same tasks, subgoals and recipe, on RoboLab-Gen-243 and on RoboLab-120 without the orchestrator, also when the demonstrations share its starts (Table~\ref{tab:ablation}).
Fine-tuned on only \method's kept episodes at those shared starts, $\pi_{0.5}$ still performs significantly better than the shared-starts demonstrations in both settings (61.7\% against 46.5\% on RoboLab-Gen-243; Sec.~\ref{sec:supp_protocol}).
On RoboLab-120 without the orchestrator, it achieves a significantly higher success rate than the $\pi_{0.5}$ collected without the orchestrator and labeled with the task instruction.
With the episodes collected without the orchestrator held fixed, the subgoal labels matter: on RoboLab-120 without the orchestrator, the variant labeled with the first subgoal the orchestrator gives at the same start significantly outperforms the one labeled with the task instruction (Table~\ref{tab:ablation}).
Collection can run $\pi_{0.5}$ alone: on these subgoal-labeled episodes, \method's recipe yields a $\pi_{0.5}$ that significantly improves upon the frozen one on RoboLab-120 without the orchestrator (32.8\% against 23.9\%) and in VoLo Full on Robolab-Vague and RoboLab-120 (Table~\ref{tab:ablation}).
With the subgoal labels held fixed, \method's $\pi_{0.5}$, collected under the orchestrator, achieves significantly more successes with every action from $\pi_{0.5}$ than the variant collected without it (Table~\ref{tab:ablation}).
Counting only successes with every action from $\pi_{0.5}$, the kind self-bootstrapping keeps (Eq.~\ref{eq:kept}), \method's $\pi_{0.5}$ on RoboLab-Gen-243 significantly raises the frozen $\pi_{0.5}$'s 44.9\% to 55.6\% (Table~\ref{tab:ablation}).
It also significantly outperforms, there and on RoboLab-Gen-729, the $\pi_{0.5}$ collected without the orchestrator with subgoal labels, and on RoboLab-Gen-729 the one labeled with the task instruction (Table~\ref{tab:ablation_729}).

A zero-shot local VLM can select the kept episodes in place of the simulator: on \method's collection, 96.4\% of the episodes Qwen3.8-27B judges successful succeed in the simulator, and it judges 89.0\% of \method's kept episodes successful (Sec.~\ref{sec:supp_protocol}).
With Qwen3.8-27B's verdicts, \method's recipe yields a $\pi_{0.5}$ that significantly improves upon the frozen one in VoLo Full on RoboLab-Gen-243 (59.7\% against 51.9\%; Table~\ref{tab:ablation}).
On RoboLab-120 without the orchestrator, however, \method's $\pi_{0.5}$ significantly outperforms the variant whose kept episodes Qwen3.8-27B selects.

\begin{table}[t]
\centering
\caption{\textbf{On RoboLab-Gen-729, counting only successes with every action from $\pi_{0.5}$ (\emph{$\pi_{0.5}$ only}), \method significantly outperforms both variants collected without the orchestrator.} Success rate (\%); \emph{VoLo Full} runs the distilled orchestrator. Bold, underline: best, second best, the frozen $\pi_{0.5}$ aside.}
\label{tab:ablation_729}
\footnotesize
\setlength{\tabcolsep}{4pt}
\begin{tabular}{lcc}
\toprule
& \multicolumn{2}{c}{\begin{tabular}[b]{@{}c@{}}VoLo Full,\\RoboLab-Gen-729\end{tabular}} \\
\cmidrule(lr){2-3}
VLA & Success & $\pi_{0.5}$ only \\
\midrule
Frozen $\pi_{0.5}$ & 59.1 & 52.4 \\
\midrule
Collected without the orchestrator & \underline{65.3} & \underline{55.0} \\
Collected without the orchestrator, subgoal labels & 63.2 & 53.2 \\
\rowcolor[HTML]{FDF0EB}\method's $\pi_{0.5}$ & \textbf{67.1} & \textbf{61.6} \\
\bottomrule
\end{tabular}
\end{table}

\paragraph{Recipe and data.}
\method's $\pi_{0.5}$ trains on its kept episodes with no outcome or advantage labels and significantly outperforms the variants trained on the whole collection with them.
In VoLo Full, it does so against the outcome-conditioned variant on RoboLab-Gen-243 and the advantage-conditioned one on the RoboLab simulator benchmarks combined; without the orchestrator, against both on RoboLab-120 (Table~\ref{tab:ablation}).
The feasible-pool $\pi_{0.5}$ also performs significantly better than its variants that follow prior work and the EXIMO-style $\pi_{0.5}$, each on at least one benchmark: on RoboLab-120 without the orchestrator, it achieves 30.3\% against 10.3\% for its scripted-demonstrations variant (Table~\ref{tab:ablation_recipe}).
On RoboLab-Gen-243, the feasible-pool $\pi_{0.5}$, whose kept episodes are only the successes with every action from $\pi_{0.5}$ (Eq.~\ref{eq:kept}), outperforms its variant that also trains on the $\pi_{0.5}$ steps of the successes where a tool ran (66.7\% against 63.4\%).
The DROID half matters: on RoboLab-120 without the orchestrator, the feasible-pool $\pi_{0.5}$ achieves a significantly higher success rate than its variant with as many simulation frames and no DROID frames (30.3\% against 20.6\%).

\method's recipe also holds with less training data and extends to multi-goal tasks.
Using only a quarter of \method's collection tasks, it yields a $\pi_{0.5}$ that significantly outperforms the frozen one in VoLo Full on RoboLab-Gen-243 (62.6\% against 51.9\%; Sec.~\ref{sec:supp_scale}).
On \method's kept episodes and those of tasks we also generate with multiple target objects (multi-goal tasks), it yields a $\pi_{0.5}$ that achieves a significantly higher success rate than the frozen one on the RoboLab simulator benchmarks combined (31.9\% against 27.5\%; Table~\ref{tab:multigoal}).

\subsection{Behavior and Cost}
\label{sec:exp_behavior}

On the RoboLab simulator benchmarks together, \method recovers significantly more often than $\pi_{0.5}$ alone in episodes that get stuck, grasp a wrong object or release the target away from its destination (30.1\% against 20.6\%; Sec.~\ref{sec:supp_failures}).
Recovery~\cite{chen2026volo} means each failure resolves or the task succeeds.

\begin{figure}[t]
\centering
\includegraphics[width=\columnwidth]{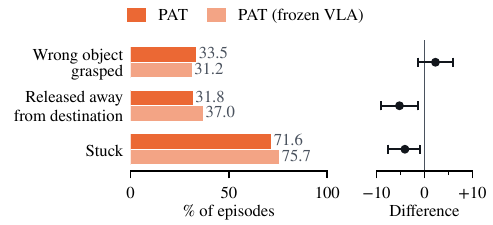}
\caption{\textbf{\method gets stuck and releases the target away from its destination in significantly fewer episodes than \method (frozen VLA).} Left: share of all episodes showing each state, on the RoboLab simulator benchmarks together; an episode can show several states and still succeed. Right: \emph{Difference}, \method's share minus that of \method (frozen VLA), with its 95\% confidence interval. \emph{Stuck}: no progress over 30 consecutive action chunks of $\pi_{0.5}$. RoboVoLo tasks where the simulator cannot tell whether the grasped or placed object is the target are left out.}
\label{fig:states}
\end{figure}

On the RoboLab simulator benchmarks together, \method has significantly fewer episodes with the target released away from its destination than \method (frozen VLA) and significantly fewer in which it gets stuck (Figure~\ref{fig:states}).
On RoboVoLo, releasing the target away from its destination is the most common failure of VoLo Full with the frozen $\pi_{0.5}$ under every orchestrator (Figure~\ref{fig:failures}), and the place tool runs in under 3\% of the episodes, leaving placement almost always to $\pi_{0.5}$ (Sec.~\ref{sec:supp_failures}).
On RoboVoLo, we take the episodes of \method and \method (frozen VLA) and restore the simulator to the states where $\pi_{0.5}$ is stuck, has grasped a wrong object or has released the target away from its destination. We run the agent from each state with each $\pi_{0.5}$ under the distilled orchestrator. From these states, \method's $\pi_{0.5}$ significantly outperforms the frozen $\pi_{0.5}$ (17.1\% against 14.0\%; Sec.~\ref{sec:supp_failures}).
On RoboLab-Gen-243 and RoboLab-Gen-729 together, in the subgoals where $\pi_{0.5}$ lifts an object, \method's $\pi_{0.5}$ also lifts the object its subgoal names before any other, significantly more often than the frozen one (76.8\% against 72.7\%; Sec.~\ref{sec:supp_grasp}).

When we resend each system's recorded calls to one server on one GPU at the same concurrency, the distilled orchestrator in \method (frozen VLA) answers a call significantly faster than the zero-shot one (median 6.08\,s against 7.25\,s on RoboVoLo; Table~\ref{tab:speed}).
It is faster because, on inputs of nearly the same length, its replies are shorter (median 49 tokens against 61; Table~\ref{tab:calls}).

\section{Conclusion}
\label{sec:conclusion}

Naively fine-tuning a VLA invoked by an orchestrator often degrades overall system success.
Executor self-bootstrapping addresses this by fine-tuning the VLA on its own successful episodes, with the orchestrator's subgoals as instructions.
A zero-shot local VLM can select these episodes, and only the VLA weights change at deployment.
With a local distilled orchestrator, \method significantly outperforms $\pi_{0.5}$ alone and the alternatives to self-bootstrapping.
It collects no demonstrations, and its fine-tuned VLA improves success over the frozen one on benchmarks held out from collection.
Both self-bootstrapping and deployment run entirely on local models, with no cloud API.

\section*{LLM Usage Statement}

Language models are part of the method: GPT-5.5 is the teacher orchestrator and Qwen3.8-27B is the distilled orchestrator (Sec.~\ref{sec:method}).
Beyond the method, we used two AI coding agents, Claude Code with Claude Opus models and Codex with GPT models, in the research and in the writing.
In the research, they wrote and debugged the code for training, evaluation and plotting, launched and monitored the experiments, and searched and summarized related work.
In the writing, they drafted and edited the text, including grammar, produced the tables and figures with scripts, checked the citations, and reviewed drafts.
Every reported number is generated by scripts from the raw result files.
We chose the research direction and the experiments, and take full responsibility for the content of this paper.

{
    \small
    \bibliographystyle{ieeenat_fullname}
    \bibliography{main}
}

\clearpage
\appendix
\pagenumbering{alph}
\renewcommand{\thetable}{\thesection.\arabic{table}}
\counterwithin{table}{section}
\maketitlesupplementary

\section*{Contents}
\noindent\hyperref[sec:supp_grasp]{\ref*{sec:supp_grasp}\hspace{1em}\nameref*{sec:supp_grasp}}\par
\noindent\hyperref[sec:supp_orch]{\ref*{sec:supp_orch}\hspace{1em}\nameref*{sec:supp_orch}}\par
\noindent\hyperref[sec:supp_failures]{\ref*{sec:supp_failures}\hspace{1em}\nameref*{sec:supp_failures}}\par
\noindent\hyperref[sec:supp_speed]{\ref*{sec:supp_speed}\hspace{1em}\nameref*{sec:supp_speed}}\par
\noindent\hyperref[sec:supp_ladder_widowx]{\ref*{sec:supp_ladder_widowx}\hspace{1em}\nameref*{sec:supp_ladder_widowx}}\par
\noindent\hyperref[sec:supp_reported]{\ref*{sec:supp_reported}\hspace{1em}\nameref*{sec:supp_reported}}\par
\noindent\hyperref[sec:supp_protocol]{\ref*{sec:supp_protocol}\hspace{1em}\nameref*{sec:supp_protocol}}\par
\noindent\hyperref[sec:supp_recipe]{\ref*{sec:supp_recipe}\hspace{1em}\nameref*{sec:supp_recipe}}\par
\noindent\hyperref[sec:supp_scale]{\ref*{sec:supp_scale}\hspace{1em}\nameref*{sec:supp_scale}}\par
\noindent\hyperref[sec:supp_multigoal]{\ref*{sec:supp_multigoal}\hspace{1em}\nameref*{sec:supp_multigoal}}\par
\noindent\hyperref[sec:supp_real]{\ref*{sec:supp_real}\hspace{1em}\nameref*{sec:supp_real}}\par

\paragraph{Evidence for training on kept frames.}
Four sets of comparisons show that training on kept frames with their subgoals helps \method's $\pi_{0.5}$. A kept frame $(o_t,\ell_t,a_t)$ in Eq.~\ref{eq:kept} pairs $\pi_{0.5}$'s observation and action with the subgoal it received, which it also receives at deployment.
On episodes collected without the orchestrator, labeling with the orchestrator's first subgoal yields a $\pi_{0.5}$ that outperforms one labeled with the zero-shot Qwen3.8-27B's rewrite of the task instruction, which also names each object by its appearance, on the RoboLab simulator benchmarks combined (Sec.~\ref{sec:supp_recipe}). Given a subgoal without the orchestrator, \method's $\pi_{0.5}$ lifts the named object first significantly more often than its variant fine-tuned on \method's kept episodes with instruction labels (Sec.~\ref{sec:supp_recipe}).
From the same restored failure states, \method's $\pi_{0.5}$ achieves a significantly higher success rate than the frozen one (Sec.~\ref{sec:supp_failures}).
On the catalog asset pool, \method's $\pi_{0.5}$ significantly outperforms its outcome- and advantage-conditioned variants with matched positives, those on scripted demonstrations and the one that also trains on the $\pi_{0.5}$ steps of the successes where a tool ran, each in some column (Table~\ref{tab:ablation_recipe}).

\section{Which object the VLA grasps first}
\label{sec:supp_grasp}

\method's $\pi_{0.5}$ lifts the object its subgoal names before any other significantly more often than the frozen $\pi_{0.5}$.
On RoboLab-Gen-243 and RoboLab-Gen-729, let $S$ be the subgoals that start with the gripper empty and the named object not yet in place, $L\subseteq S$ those where $\pi_{0.5}$ lifts an object before the subgoal ends, and $N\subseteq L$ those where it lifts the named object first.
A word list matches lifted objects to the subgoal's wording; we omit unmatched subgoals.
For \method's $\pi_{0.5}$, $|N|/|L|=76.8\%$ against the frozen one's 72.7\%, and $|N|/|S|=67.4\%$ against 59.9\%, both significant.

\section{Self-bootstrapping under other orchestrators}
\label{sec:supp_orch}

\begin{figure*}[t]
\centering
\includegraphics[width=\textwidth]{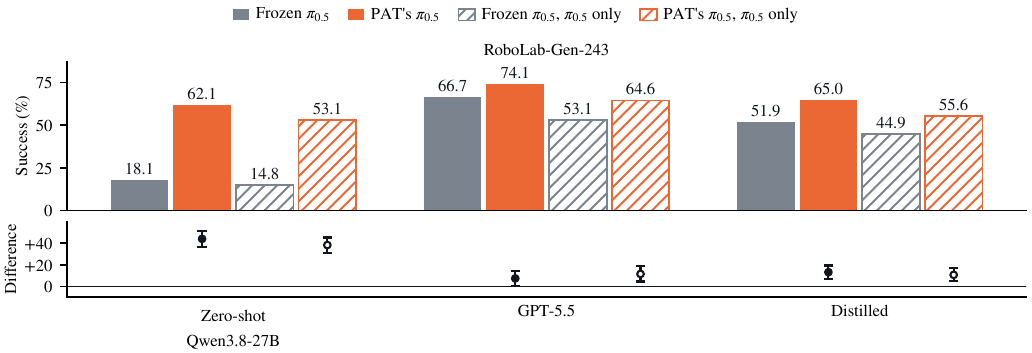}
\caption{\textbf{On RoboLab-Gen-243, \method's $\pi_{0.5}$ outperforms the frozen $\pi_{0.5}$ under every orchestrator. It does so significantly under \emph{Distilled} and \emph{Zero-shot Qwen3.8-27B}, and under \emph{GPT-5.5} in \emph{$\pi_{0.5}$ only}.} VoLo Full throughout. Hatched bars and hollow markers: \emph{$\pi_{0.5}$ only}, successes with every action from $\pi_{0.5}$. \emph{Difference}: \method's $\pi_{0.5}$ minus the frozen one, with its confidence interval.}
\label{fig:orchestrator_swap}
\end{figure*}

On RoboLab-Gen-243 under the zero-shot Qwen3.8-27B, \method's $\pi_{0.5}$ significantly outperforms the frozen one (62.1\% against 18.1\%; Figure~\ref{fig:orchestrator_swap}).
Under GPT-5.5, it achieves a higher success rate and significantly more successes with every action from $\pi_{0.5}$.
Here we replace VoLo Full's distilled orchestrator with one that collected none of the training episodes of \method's $\pi_{0.5}$, the zero-shot Qwen3.8-27B or GPT-5.5, and compare that $\pi_{0.5}$ with the frozen one under each.

\section{Failures and recovery}
\label{sec:supp_failures}

\begin{figure*}[t]
\centering
\includegraphics[width=\textwidth]{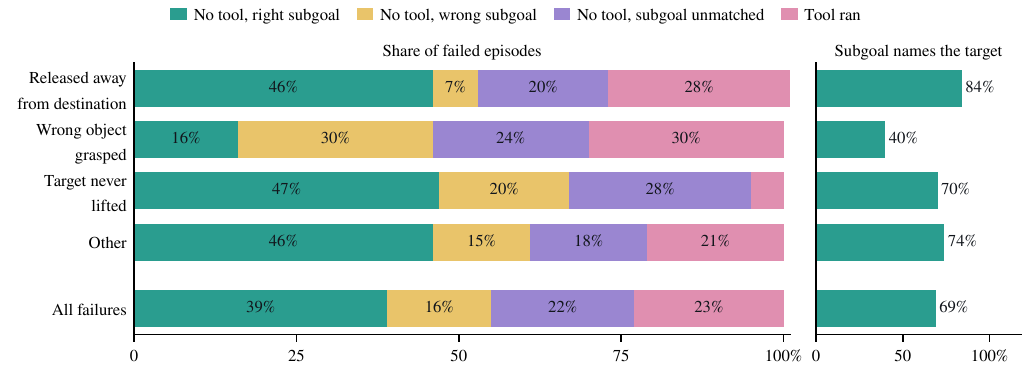}
\caption{\textbf{In most failed RoboVoLo episodes no tool ran. When the subgoal names a matched scene object, tool or not, it names the target in most of \emph{Released away from destination}, \emph{Target never lifted} and \emph{Other}.} VoLo Full, frozen $\pi_{0.5}$, four orchestrators. Judged subgoal: at the release, first after a wrong grasp, else first planned. \emph{Right subgoal} names target and destination, \emph{wrong subgoal} another object or destination, \emph{subgoal unmatched} none; right panel: target only.}
\label{fig:failure_attribution}
\end{figure*}

In VoLo Full with the frozen $\pi_{0.5}$ and the distilled orchestrator, a grasp or place tool executes in 17\% of the RoboVoLo episodes, and no tool completes in 79\% of the failures that release the target away from its destination.
For every orchestrator the place tool runs in under 3\% of the episodes, so placement is almost always left to $\pi_{0.5}$.
Sending these placements to the place tool does not recover them: on Robolab-Vague with the zero-shot Qwen3.8-27B orchestrator, a variant of VoLo Full that calls the place tool once the target is lifted, whenever the subgoal names a destination, succeeds in 10.6\% of episodes, the same as VoLo Full.
On RoboVoLo, no tool ran in 77\% of the four orchestrators' failures (Figure~\ref{fig:failure_attribution}).
Among failures whose subgoal names an object we can match to the scene, the subgoal names the target in most that release the target away from its destination or never lift it, and another object in most that grasp a wrong object.
In most failures $\pi_{0.5}$ thus executed every subgoal, the setting executor self-bootstrapping trains in (Sec.~\ref{sec:method_bootstrap}).

On the RoboLab simulator benchmarks together, with three episodes per task, \method recovers significantly more often than $\pi_{0.5}$ alone in episodes that get stuck, grasp a wrong object or release the target away from its destination (30.1\% against 20.6\% of such episodes).
To compare the two $\pi_{0.5}$ from the same failure states, we take the RoboVoLo episodes of \method and of \method (frozen VLA).
Wherever $\pi_{0.5}$ is stuck, has grasped a wrong object or has released the target away from its destination, we restore the simulator to the step of the orchestrator's first call during that failure, with the plan of subgoals in effect then.
From each restored state the agent runs once with each $\pi_{0.5}$ for the rest of the step limit: the distilled orchestrator starts from the restored plan and then monitors, replans and calls tools as in any episode.

\begin{figure*}[t]
\centering
\includegraphics[width=\textwidth]{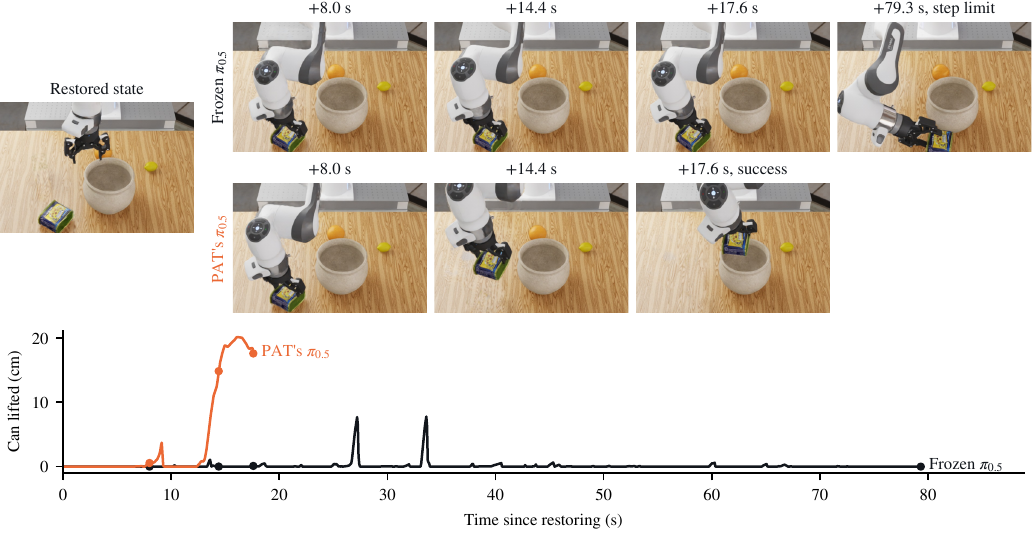}
\caption{\textbf{From the same restored state, \method's $\pi_{0.5}$ places the can in the vase, while the frozen one never holds it up.} A RoboVoLo state with the can released outside the vase; under the distilled orchestrator, each $\pi_{0.5}$ receives only the subgoal \emph{Place the green-and-blue can into the beige vase}. Top: front-camera images headed by time since restoring, the last also by outcome. Bottom: can height above its restored position; dots mark the images.}
\label{fig:recovery}
\end{figure*}

From all restored states, \method's $\pi_{0.5}$ achieves a significantly higher success rate than the frozen one (17.1\% against 14.0\%), and also from the states after $\pi_{0.5}$ released the target away from its destination.
From these states, \method's $\pi_{0.5}$ also picks the target up again, lifting it at least 5\,cm and holding it there for a second, significantly more often than the frozen $\pi_{0.5}$ (52.4\% against 42.2\%).
Of the states after $\pi_{0.5}$ released the target away from its destination, we take those from which only \method's $\pi_{0.5}$ completes the task and show in Figure~\ref{fig:recovery} the one whose target lies farthest from the gripper.
From this state, whose target is a can and whose destination is a vase, \method's $\pi_{0.5}$ picks the can up and places it in the vase, while the frozen one never holds it up.

\begin{figure}[t]
\centering
\includegraphics[width=\columnwidth]{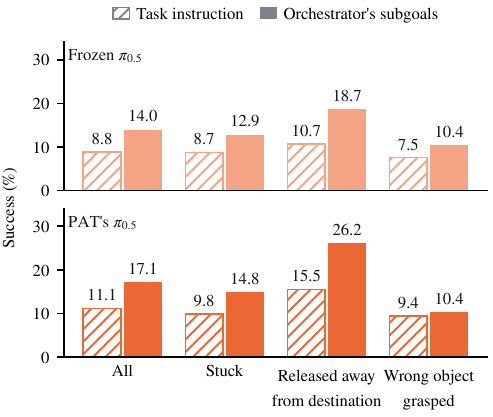}
\caption{\textbf{From all restored states, each $\pi_{0.5}$ performs significantly better with the orchestrator's subgoals than with the task instruction.} Success rate (\%) of each $\pi_{0.5}$ from the restored RoboVoLo states, under the distilled orchestrator. \emph{Task instruction}: $\pi_{0.5}$ receives the task instruction in place of every subgoal the orchestrator sends it. Where several kinds of failure share a restored step, the state counts in each kind and once in \emph{All}.}
\label{fig:restored_sentence}
\end{figure}

From the same restored states, we also run each $\pi_{0.5}$ with the task instruction in place of the orchestrator's subgoals, while the orchestrator plans, monitors and calls tools as before.
The subgoals give each $\pi_{0.5}$ a higher success rate than the task instruction does from each kind of restored state (Figure~\ref{fig:restored_sentence}). They do so significantly for both $\pi_{0.5}$ from all states and from those after $\pi_{0.5}$ released the target away from its destination, and for \method's $\pi_{0.5}$ also significantly from the stuck ones.
With the task instruction, \method's $\pi_{0.5}$ outperforms the frozen $\pi_{0.5}$ from each kind of restored state.

\section{Time per episode}
\label{sec:supp_speed}
\begin{table}[t]
\centering
\caption{\textbf{On the same server, the distilled orchestrator in \method (frozen VLA) answers a call significantly faster than the zero-shot Qwen3.8-27B.} Median time per orchestrator call; the test compares per-task means. Rows named only by a vision-language model run it zero-shot as VoLo Full's orchestrator, with the frozen $\pi_{0.5}$; GPT-5.5's times are its API's, in the runs that measure success rates. \emph{Same server}: the calls recorded in each open-source system's own episodes, resent to one server on one GPU, at the same concurrency for every system. \emph{\method (frozen VLA), Qwen3.5-9B}: its orchestrator distilled into Qwen3.5-9B in place of Qwen3.8-27B, with the same recipe. Bold, underline: lowest, second lowest per column, within the \emph{Same server} rows.}
\label{tab:speed}
\footnotesize
\setlength{\tabcolsep}{3pt}
\begin{tabular}{@{}llrr@{}}
\toprule
System & GPU & \begin{tabular}[b]{@{}r@{}}RoboVoLo (s)\end{tabular} & \begin{tabular}[b]{@{}r@{}}Robolab-\\Vague (s)\end{tabular} \\
\midrule
\multicolumn{4}{l}{\textit{Closed-source}} \\
GPT-5.5 & API & 4.99 & 4.59 \\
\midrule
\multicolumn{4}{l}{\textit{Same server}} \\
Qwen3.5-9B & 1× L40S & \underline{2.13} & \underline{2.06} \\
Qwen3.8-27B & 1× L40S & 7.25 & 6.89 \\
\rowcolor[HTML]{FDF0EB}PAT (frozen VLA) & 1× L40S & 6.08 & 5.72 \\
\rowcolor[HTML]{FDF0EB}PAT & 1× L40S & 5.38 & 5.13 \\
\rowcolor[HTML]{FDF0EB}PAT (frozen VLA), Qwen3.5-9B & 1× L40S & \textbf{1.89} & \textbf{1.74} \\
\bottomrule
\end{tabular}
\end{table}

\begin{table}[t]
\centering
\caption{\textbf{The distilled orchestrator in \method (frozen VLA) has shorter replies than the zero-shot Qwen3.8-27B on inputs of nearly the same length.} Median length of an orchestrator call's prompt (\emph{input}) and reply (\emph{output}) when the calls each system recorded on the same tasks and starts are resent to one server on one GPU at the same concurrency; the test compares per-task means.}
\label{tab:calls}
\footnotesize
\setlength{\tabcolsep}{3pt}
\begin{tabular}{@{}lrrrr@{}}
\toprule
 & \begin{tabular}[b]{@{}r@{}}RoboVoLo\\input\\(tokens)\end{tabular} & \begin{tabular}[b]{@{}r@{}}RoboVoLo\\output\\(tokens)\end{tabular} & \begin{tabular}[b]{@{}r@{}}Robolab-\\Vague input\\(tokens)\end{tabular} & \begin{tabular}[b]{@{}r@{}}Robolab-\\Vague output\\(tokens)\end{tabular} \\
\midrule
Qwen3.8-27B & 5751 & 61 & 5731 & 61 \\
PAT (frozen VLA) & 5723 & 49 & 5701 & 48 \\
\bottomrule
\end{tabular}
\end{table}

\begin{table*}[t]
\centering
\caption{\textbf{Same-server and per-episode timings measure every open-source orchestrator on the same starts under the same load.} The benchmarks, episodes and serving of the open-source orchestrators behind each timing measurement.}
\label{tab:timing_protocol}
\footnotesize
\setlength{\tabcolsep}{4pt}
\begin{tabular}{@{}ll>{\raggedright\arraybackslash}p{15em}>{\raggedright\arraybackslash}p{15em}@{}}
\toprule
 & Benchmarks & Episodes & Serving \\
\midrule
Time and tokens per call, same server & RoboVoLo, Robolab-Vague & 48 drawn at random; their recorded calls resent & one server on one L40S, at the same concurrency and with the original intervals between calls \\
Time per episode & RoboVoLo, Robolab-Vague & all episodes of the runs that measure success rates; their recorded calls resent, their actions and tool computation kept & as in the row above, in batches of 46 or 48 episodes \\
Time per episode & DOMINO & separate runs on the same starts & one L40S each, one episode at a time \\
\bottomrule
\end{tabular}
\end{table*}

\paragraph{Parts of an episode's time.}
The agent pauses the simulation while the orchestrator replies, so an episode's time is
\begin{equation}
T_{\mathrm{episode}}=N/f+W_{\mathrm{orch}}+W_{\mathrm{tool}},
\label{eq:time}
\end{equation}
$N$ actions at control rate $f$, the wait for the orchestrator and tool computation.
The simulators' wall clock varies with machine load, so we count actions at real-robot time, at each benchmark's control rate $f$ (15\,Hz on RoboLab, 10\,Hz on DOMINO), and measure $W_{\mathrm{orch}}$ and $W_{\mathrm{tool}}$ from logs; $\pi_{0.5}$ inference is common to every system, not counted.

\begin{figure*}[t]
\centering
\includegraphics[width=\textwidth]{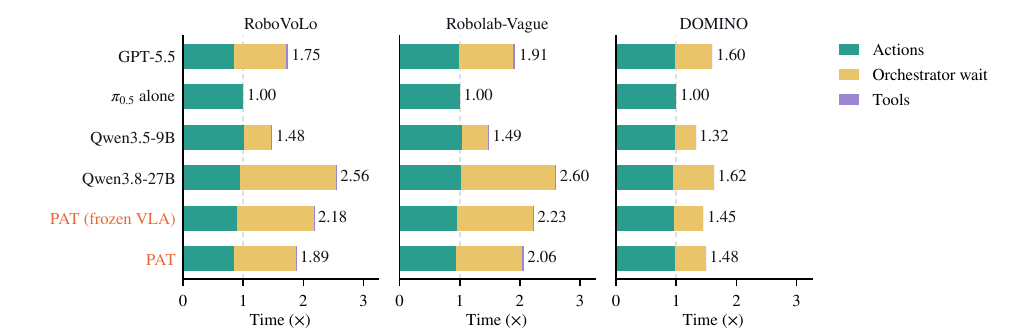}
\caption{\textbf{\method runs an episode faster than VoLo Full with the zero-shot Qwen3.8-27B.} \emph{Time}: total time over the timed episodes relative to $\pi_{0.5}$ alone on the same tasks and starts, split into actions, the wait for the orchestrator while the simulation is paused, and tool computation.}
\label{fig:time}
\end{figure*}

\paragraph{Timing protocol.}
We time RoboVoLo, Robolab-Vague, and DOMINO; on all three, GPT-5.5's waits are its API's. On RoboVoLo and Robolab-Vague, the orchestrator has the grasp and place tools. These tools are built for the DROID-configured Franka, so VoLo Full has none on DOMINO's bimanual robot. As $\pi_{0.5}$ alone does not pause, its time is $N/f$.
The simulator, $\pi_{0.5}$ and the tools run on L40S GPUs in all rows, $\pi_{0.5}$ sharing one with the tools.
The runs that measure success rates give the \emph{Closed-source} row of Table~\ref{tab:speed}. In those runs, the open-source orchestrators' servers carried different loads. That table's \emph{Same server} rows and Figure~\ref{fig:time} time the wait for the orchestrator of every open-source system on the same starts at the same concurrency, and Table~\ref{tab:calls} counts the \emph{Same server} calls' tokens. Table~\ref{tab:timing_protocol} gives each measurement's episodes and serving.

\paragraph{Results.}
\method and \method (frozen VLA) both run an episode faster than VoLo Full with the zero-shot Qwen3.8-27B on RoboVoLo, Robolab-Vague, and DOMINO, and most of the time they save is in the wait for the orchestrator (Figure~\ref{fig:time}).
On the \emph{Same server} rows, the distilled orchestrator in \method (frozen VLA) answers a call significantly faster than the zero-shot Qwen3.8-27B on RoboVoLo and Robolab-Vague as its replies are significantly shorter, on inputs of nearly the same length (Table~\ref{tab:calls}). On \method's row, which resends the calls recorded in its own episodes, the distilled orchestrator also answers faster than the zero-shot Qwen3.8-27B on both.

\paragraph{Training cost.}
Self-bootstrapping costs time only before deployment and leaves the deployed agent's computation unchanged: \method's round on RoboLab took 35 hours to collect its 2,000 episodes on five L40S GPUs, one serving the orchestrator, and 6 hours to fine-tune on four H100 GPUs.

\section{Other robots, simulators and VLAs}
\label{sec:supp_ladder_widowx}

LADDER's other two suites, SimplerEnv-Long and RobotArena-$\infty$-Long, run a WidowX arm whose VLA is LADDER's Bridge policy.
Our tools and the self-bootstrapped $\pi_{0.5}$ are built for the DROID-configured Franka, and LADDER releases the Bridge policy's weights and inference code without its training code, so here we replace only the orchestrator.
The distilled orchestrator writes the subgoal sentence the Bridge policy receives, judges completion every 20 and 15 steps respectively, as LADDER configures VoLo, and re-plans after a failure.
Both suites follow LADDER's protocol (Table~\ref{tab:protocol}), with at most 100 steps per subgoal.
On both suites the distilled orchestrator significantly outperforms the zero-shot one, the Bridge policy alone and TiPToP; it also performs significantly better than \emph{Periodic trigger} on SimplerEnv-Long and better on RobotArena-$\infty$-Long (Table~\ref{tab:ladder_widowx}).

On MolmoSpaces, \method (frozen VLA) with a frozen Cosmos3-Nano-Policy in place of $\pi_{0.5}$ also significantly outperforms that policy alone on Pick and Close, and outperforms it on Pick \& Place and on the average of these three tasks (Table~\ref{tab:molmo_cosmos3}).
With the frozen $\pi_{0.5}$, \method's orchestrator outperforms the zero-shot Qwen3.8-27B on all four MolmoSpaces tasks (Table~\ref{tab:molmo_tasks}).
With \method's $\pi_{0.5}$, it also outperforms the zero-shot Qwen3.8-27B on RoboVoLo, Robolab-Vague, RoboLab-Long and MolmoSpaces' Pick and Pick \& Place, significantly on Robolab-Vague and Pick \& Place (28.8\% against 15.6\% on the latter; Table~\ref{tab:ablation_further}).

\section{Reported rows from two sources}
\label{sec:supp_reported}
\begin{table*}[t]
\centering
\caption{\textbf{The reported columns of each of the three systems come from two sources, of which only LADDER names the VLM and settings it runs.} \emph{Columns}: the benchmarks we copy from each source; \emph{Not named}: the source names no VLM; a blank \emph{Settings} cell: it names no settings.}
\label{tab:reported_sources}
\footnotesize
\setlength{\tabcolsep}{4pt}
\begin{tabular}{@{}lll>{\raggedright\arraybackslash}p{17em}>{\raggedright\arraybackslash}p{9em}@{}}
\toprule
 & Columns & Source & VLM & Settings \\
\midrule
CaP-X single & RoboVoLo, Robolab-Vague & VoLo~\cite{chen2026volo} & Not named; the release~\cite{fu2026cap} queries Gemini~3.1~Pro &  \\
 & RoboLab-Long & LADDER~\cite{petkov2026ladderlonghorizonrobotmanipulation} & Gemini 3.7 Flash & temperature 1.0 \\
\midrule
TiPToP & RoboVoLo, Robolab-Vague & VoLo~\cite{chen2026volo} & Not named; the release~\cite{shen2026tiptop} queries Gemini Robotics-ER without thinking &  \\
 & RoboLab-Long & LADDER~\cite{petkov2026ladderlonghorizonrobotmanipulation} & Gemini 3.7 Flash & temperature 0, low reasoning effort \\
\midrule
VoLo & RoboLab-120 Default & RoboLab leaderboard~\cite{yang2026robolabhighfidelitysimulationbenchmark} & Not named &  \\
 & RoboLab-Long & LADDER~\cite{petkov2026ladderlonghorizonrobotmanipulation} & Gemini 3.7 Flash, VoLo's released prompts & temperature 0 \\
\bottomrule
\end{tabular}
\end{table*}

Of the rows we copy into Table~\ref{tab:volo}, those named by a vision-language model run VoLo Full.
Three of the copied Table~\ref{tab:volo} rows each combine two sources, of which only LADDER names the VLM and settings it runs (Table~\ref{tab:reported_sources}).
LADDER runs the multi-turn variant of CaP-X over high-level primitives with a single VLM.
After each program, a second query compares the frames before and after execution and decides whether to regenerate it.
LADDER locates the named object by SAM3~\cite{carion2026sam} segmentation lifted into 3D with depth, and grasps from straight above its bounding box instead of with Contact-GraspNet.
Since LADDER runs CaP-X with a single VLM, we report it in the \emph{CaP-X single} row.
TiPToP perceives the scene once and plans open-loop: a VLM extracts object boxes and goal predicates, and cuTAMP~\cite{shen2024differentiable} with cuRobo~\cite{sundaralingam2023curobo} solves the motion.
VoLo's default VLM, Claude Opus 4.6, has its own row.
VoLo reports RoboVoLo's Common Sense and Memory suites over slightly fewer tasks than we run. Some copied rows run other episode counts.

\section{Training recipes and evaluation protocol}
\label{sec:supp_protocol}
\begin{algorithm}[t]
\caption{One round of executor self-bootstrapping.}
\label{alg:round}
\begin{algorithmic}[1]
\Require orchestrator $O$; frozen VLA weights $\theta_0$; task generator; success label $y$; replay data $\mathcal{D}_{\mathrm{DROID}}$
\State $\mathcal{D}_{\mathrm{self}}\gets\emptyset$
\For{each of 200 generated tasks $g$}
  \For{each of 10 episodes}
    \State $s_0\gets$ layout of $g$ with the target object randomly shifted and rotated
    \State $\tau\gets$ episode of VoLo Full with $O$, $\pi_{\theta_0}$ from $s_0$, or of $\pi_{\theta_0}$ alone on $g$'s instruction
    \If{$y(\tau)=1$ and no tool ran in $\tau$}
      \State \textbf{if} $\pi_{\theta_0}$ ran alone, $\ell_t\gets$ the first subgoal $O$ gives at $s_0$ for every $t$
      \State $\mathcal{D}_{\mathrm{self}}\gets\mathcal{D}_{\mathrm{self}}\cup\{(o_t,\ell_t,a_t): c_t=\pi_{0.5}\}$
    \EndIf
  \EndFor
\EndFor
\State $\theta\gets\theta_0$
\For{each of 20k steps}
  \State $B\gets$ 32 frames, half from $\mathcal{D}_{\mathrm{self}}$, half from $\mathcal{D}_{\mathrm{DROID}}$
  \State $\theta\gets$ AdamW step on $\mathcal{L}(\theta)$ over $B$
\EndFor
\State \Return VoLo Full with $O$ and $\pi_{\theta}$
\end{algorithmic}
\end{algorithm}
\begin{table*}[t]
\centering
\caption{\textbf{The feasible-pool $\pi_{0.5}$ and its variants that follow prior work collect as many episodes and train for as many steps as \method's $\pi_{0.5}$.} The conditioned variants reuse the feasible-pool $\pi_{0.5}$'s collection; the other two variants collect anew on its tasks and starts. \emph{Positive frames}: the kept episodes' frames, or the high-advantage ones for the advantage-conditioned variant.}
\label{tab:data}
\footnotesize
\setlength{\tabcolsep}{3pt}
\begin{tabular}{@{}lrrrrrr@{}}
\toprule
& \multicolumn{1}{c}{\begin{tabular}[b]{@{}c@{}}Catalog\\asset pool\end{tabular}} & \multicolumn{5}{c}{Feasible asset pool} \\
\cmidrule(lr){2-2}\cmidrule(lr){3-7}
 & \begin{tabular}[b]{@{}r@{}}PAT's\\$\pi_{0.5}$\end{tabular} & \begin{tabular}[b]{@{}r@{}}Feasible-\\pool $\pi_{0.5}$\end{tabular} & \begin{tabular}[b]{@{}r@{}}Outcome-\\conditioned\end{tabular} & \begin{tabular}[b]{@{}r@{}}Advantage-\\conditioned\end{tabular} & \begin{tabular}[b]{@{}r@{}}Scripted\\demonstrations\end{tabular} & \begin{tabular}[b]{@{}r@{}}Collected\\without the\\orchestrator\end{tabular} \\
\midrule
Training steps & 20k & 20k & 20k & 20k & 20k & 20k \\
Positive frames & 242k & 266k & 266k & 127k & 440k & 375k \\
\bottomrule
\end{tabular}
\end{table*}

\begin{table*}[t]
\centering
\caption{\textbf{On each evaluation set, every system runs the same tasks and the same starts.} \emph{VLA}: the pretrained weights, run frozen or fine-tuned by self-bootstrapping; \emph{Episode limit}: in seconds or the benchmark's control steps; \emph{Tools}: whether the orchestrator has the grasp and place tools; \emph{Episodes}: one system's, both tracks together on LIBERO-MAX Lite. Rows below the rule are the generated evaluation sets of the self-bootstrapping experiments.}
\label{tab:protocol}
\footnotesize
\setlength{\tabcolsep}{3.5pt}
\begin{tabular}{@{}llllllrr@{}}
\toprule
 & Simulator & Robot & VLA & \begin{tabular}[b]{@{}r@{}}Episode\\limit\end{tabular} & Tools & Tasks & Episodes \\
\midrule
RoboVoLo & Isaac Sim~\cite{mittal2025isaac} & Franka & $\pi_{0.5}$-DROID & 60–270 s & yes & 126 & 378 \\
Robolab-Vague & Isaac Sim & Franka & $\pi_{0.5}$-DROID & 20–300 s & yes & 120 & 360 \\
RoboLab-120 & Isaac Sim & Franka & $\pi_{0.5}$-DROID & 20–300 s & yes & 120 & 360 \\
RoboLab-120, ten per task & Isaac Sim & Franka & $\pi_{0.5}$-DROID & 20–300 s & yes & 120 & 1200 \\
LADDER RoboLab-Long & Isaac Sim & Franka & $\pi_{0.5}$-DROID & 900–4950 steps & yes & 44 & 352 \\
MolmoSpaces & MuJoCo~\cite{todorov2012mujoco} & Franka & $\pi_{0.5}$-DROID & 450–650 steps & yes & 4 & 3915 \\
LIBERO-Plus & MuJoCo & Franka & $\pi_{0.5}$-LIBERO & 220–520 steps & yes & 10,030 & 10,030 \\
LIBERO-MAX Lite & MuJoCo & Franka & $\pi_{0.5}$-LIBERO & 220–520 steps & yes & 800 & 1600 \\
DOMINO & SAPIEN & Aloha-AgileX & $\pi_{0.5}$-DOMINO & 400–1700 steps & no & 35 & 3500 \\
LADDER SimplerEnv-Long & SAPIEN & WidowX & Bridge policy & 100 steps per subgoal & no & 54 & 1296 \\
LADDER RobotArena-$\infty$-Long & Genesis & WidowX & Bridge policy & 100 steps per subgoal & no & 47 & 376 \\
\midrule
RoboLab-Gen-243 & Isaac Sim & Franka & $\pi_{0.5}$-DROID & 30 s & yes & 243 & 243 \\
RoboLab-Gen-729 & Isaac Sim & Franka & $\pi_{0.5}$-DROID & 30 s & yes & 729 & 729 \\
\bottomrule
\end{tabular}
\end{table*}

\begin{table}[t]
\centering
\caption{\textbf{With Cosmos3-Nano-Policy~\cite{agarwal2026cosmos} in place of $\pi_{0.5}$, \method (frozen VLA) significantly outperforms Cosmos3-Nano-Policy alone on Pick and Close.} Success rate (\%) on MolmoSpaces' Pick, Pick \& Place and Close; \emph{Average} weighs them equally. Bold, underline: best, second best.}
\label{tab:molmo_cosmos3}
\footnotesize
\setlength{\tabcolsep}{4pt}
\begin{tabular}{lcccc}
\toprule
& \multicolumn{4}{c}{MolmoSpaces} \\
\cmidrule(lr){2-5}
System & Pick & \begin{tabular}[b]{@{}c@{}}Pick \&\\Place\end{tabular} & Close & Average \\
\midrule
Cosmos3-Nano-Policy alone & \underline{68.5} & \underline{39.7} & \underline{77.8} & \underline{62.0} \\
\rowcolor[HTML]{FDF0EB}PAT (frozen VLA) & \textbf{73.5} & \textbf{41.4} & \textbf{86.4} & \textbf{67.1} \\
\bottomrule
\end{tabular}
\end{table}

\begin{table*}[t]
\centering
\caption{\textbf{\method significantly outperforms $\pi_{0.5}$ alone on Pick, Pick \& Place and Close.} Success rate (\%) on MolmoSpaces' four tasks; \emph{Average} weighs them equally. \emph{Qwen3.8-27B}: VoLo Full with it zero-shot as orchestrator and the frozen $\pi_{0.5}$; \method runs the $\pi_{0.5}$ of its MolmoSpaces round, and each \emph{\method orchestrator w/} row runs \method's orchestrator with the named $\pi_{0.5}$, which trains on no MolmoSpaces episodes. \emph{Subgoal labels}: each episode labeled with the orchestrator's first subgoal at its start. Bold, underline: best, second best.}
\label{tab:molmo_tasks}
\footnotesize
\setlength{\tabcolsep}{3.3pt}
\begin{tabular}{lccccc}
\toprule
& \multicolumn{5}{c}{MolmoSpaces} \\
\cmidrule(lr){2-6}
System & Pick & \begin{tabular}[b]{@{}c@{}}Pick \&\\Place\end{tabular} & Open & Close & Average \\
\midrule
$\pi_{0.5}$ alone & 32.9 & 17.2 & 20.6 & 66.9 & 34.4 \\
Qwen3.8-27B & 31.3 & 8.3 & 18.4 & 74.2 & 33.1 \\
\rowcolor[HTML]{FDF0EB}PAT (frozen VLA) & 31.5 & 17.3 & \textbf{21.1} & 75.1 & 36.2 \\
PAT orchestrator w/ DROID-only $\pi_{0.5}$ & 32.1 & 18.8 & 17.0 & 57.4 & 31.3 \\
PAT orchestrator w/ $\pi_{0.5}$ collected w/o the orchestrator & 38.8 & 25.0 & 20.2 & 74.8 & 39.7 \\
PAT orchestrator w/ $\pi_{0.5}$ collected w/o the orchestrator, w/ subgoal labels & \textbf{47.0} & \underline{25.3} & \underline{20.7} & \underline{75.4} & \underline{42.1} \\
\rowcolor[HTML]{FDF0EB}PAT & \underline{46.1} & \textbf{28.8} & 19.7 & \textbf{78.3} & \textbf{43.2} \\
\bottomrule
\end{tabular}
\end{table*}

\begin{table*}[t]
\centering
\caption{\textbf{Distillation trains a LoRA on the orchestrator; fine-tuning $\pi_{0.5}$-DROID trains all of its weights.} \emph{Half DROID}: half of each batch from DROID, half from the round's kept episodes.}
\label{tab:recipes}
\footnotesize
\setlength{\tabcolsep}{4pt}
\begin{tabular}{@{}lll@{}}
\toprule
 & Distillation & $\pi_{0.5}$ \\
\midrule
Initial weights & Qwen3.8-27B & $\pi_{0.5}$-DROID \\
Trained weights & LoRA: rank 64, alpha 128, dropout 0.05 & All \\
Training duration & 4 epochs & 20k steps \\
Batch & 32, effective & 32, half DROID \\
Optimizer & AdamW, $\beta_1=0.9$, $\beta_2=0.999$, weight decay 0 & AdamW, $\beta_1=0.9$, $\beta_2=0.95$, weight decay $10^{-10}$ \\
Gradient clipping & Norm 1 & Norm 1 \\
Peak learning rate & $10^{-4}$ & $2.5\times10^{-5}$ \\
Warmup & 10\% of steps & 1k steps, linear \\
Decay & Cosine & Cosine to $2.5\times10^{-6}$ at step 30k \\
Weight averaging & None & Moving average, decay 0.99 \\
\bottomrule
\end{tabular}
\end{table*}

\begin{table*}[t]
\centering
\caption{\textbf{\method keeps fewer frames in total than the scripted demonstrations hold, over all starts and over the shared starts. Fine-tuning \method's $\pi_{0.5}$ for fewer steps on its kept episodes at the shared starts draws each frame less often than fine-tuning on the demonstrations there.} Each row is a $\pi_{0.5}$ fine-tuned on scripted demonstrations of \method's collection tasks or on \method's kept episodes. The demonstrations and \method's collection run from the same starts, the initial scenes of the collection tasks. \emph{Shared starts}: these rows train only on the starts that yielded both a demonstration and a kept episode; the other rows train on every start that yielded theirs. \emph{Passes over frames}: how often fine-tuning draws each simulation frame on average.}
\label{tab:catalog_data}
\footnotesize
\setlength{\tabcolsep}{4pt}
\begin{tabular}{@{}lrrrrr@{}}
\toprule
 & Episodes & Tasks & Frames & \begin{tabular}[b]{@{}r@{}}Passes over\\frames\end{tabular} & \begin{tabular}[b]{@{}r@{}}Training\\steps\end{tabular} \\
\midrule
Scripted demonstrations, shared starts & 514 & 129 & 157k & 2.0 & 20k \\
PAT's $\pi_{0.5}$, shared starts & 514 & 129 & 130k & 2.5 & 20k \\
PAT's $\pi_{0.5}$, shared starts, 15k steps & 514 & 129 & 130k & 1.8 & 15k \\
\midrule
Scripted demonstrations & 927 & 161 & 286k & 1.1 & 20k \\
PAT's $\pi_{0.5}$ & 909 & 169 & 242k & 1.3 & 20k \\
\bottomrule
\end{tabular}
\end{table*}

\subsection{Orchestrator distillation}
\label{sec:supp_distill}
GPT-5.5 runs VoLo Full on Robolab-Vague's 33 distillation tasks in two runs, and we distill the orchestrator on the 2,080 orchestrator calls of their 526 successful episodes.
In the second run, we drop the object in the gripper, or move the object under the gripper to a free spot nearby, during execution; this run's 154 successful episodes give 592 of these calls.
We fine-tune Qwen3.8-27B with LoRA (Table~\ref{tab:recipes}).
LoRA adapts the attention and MLP projections in the language model's full- and linear-attention layers; those of the vision encoder; and the projector between them.
Token embeddings, normalization layers and all other weights stay frozen, so training updates 499M parameters, 1.8\% of the model.
The merged model is quantized to FP8 with the block scheme of Qwen's FP8 release, served without thinking.
We also distill Qwen3.5-9B and Inkling-2-Mini\footnote{\href{https://thinkingmachines.ai/news/inkling-2-mini/}{\nolinkurl{thinkingmachines.ai/news/inkling-2-mini}}}, a 26B-parameter looped mixture-of-experts vision-language model, on the same calls (Sec.~\ref{sec:supp_scale}).
The zero-shot Qwen3.8-27B is Qwen's FP8 release, served without thinking; distilled or zero-shot, Qwen3.5-9B is served in FP8.
Inkling-2-Mini trains with its quantized experts frozen; distilled or zero-shot, it is served without thinking, and zero-shot with replies constrained to JSON.

\subsection{Self-bootstrapping on RoboLab}

\begin{figure*}[t]
\centering
\includegraphics[width=\textwidth]{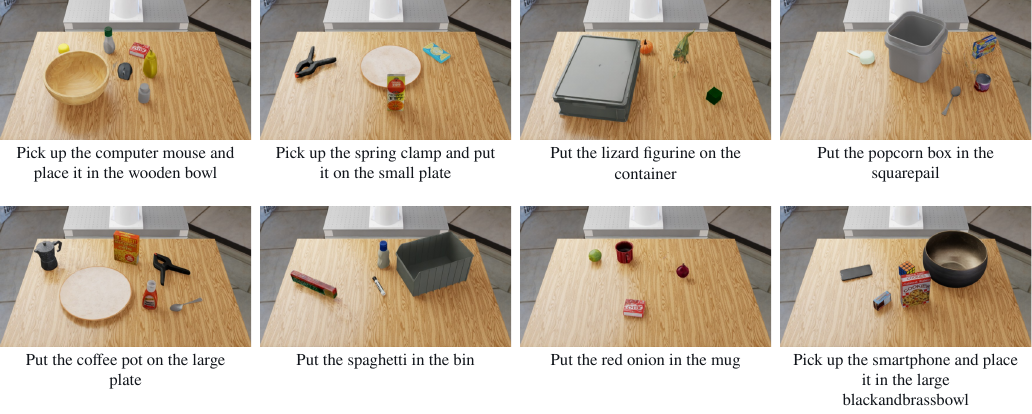}
\caption{\textbf{\method's generator composes collection tasks from objects and containers across RoboLab's catalog.} Each panel: the front-camera image at the start of a kept episode of one of \method's collection tasks, above the task's instruction. No target object shown is in the feasible asset pool.}
\label{fig:gen_tasks}
\end{figure*}

\paragraph{Collection.}
Algorithm~\ref{alg:round} lists \method's round in the notation of Sec.~\ref{sec:method_bootstrap}.
The catalog asset pool holds the 114 objects and 37 containers the generator takes from RoboLab's catalog (Figure~\ref{fig:gen_tasks}).
The feasible asset pool instead draws on the objects and containers in RoboVoLo's and Robolab-Vague's scenes that the generator can use; an object or container $x$ enters it if, in the VoLo Full episodes we ran with the frozen $\pi_{0.5}$, both on RoboVoLo and Robolab-Vague and for distillation,
\begin{equation}
n(x)\ge 10,\quad s(x)\ge 0.30,\quad m(x)\ge 1,
\label{eq:pool}
\end{equation}
where, over each episode's target objects, $n$ counts those that are $x$ or go in or on $x$. Of them, $s$ is the share $\pi_{0.5}$ moves as the task asks with no tool, and $m$ counts those it moves into or onto a container as the task asks with no tool.
The feasible asset pool holds 27 objects and 18 containers.
Of the systems in Table~\ref{tab:volo}, only the EXIMO-style $\pi_{0.5}$ trains on the feasible asset pool.
The agent runs 10 episodes on each of 200 generated tasks.
Each start shifts the target object by an offset drawn uniformly within $\pm$10\,cm along each horizontal axis, redrawn while it would leave the workspace or overlap another object, and turns it about the vertical axis by an angle drawn uniformly from the full circle.
The container and the distractors stay where the generator placed them.
Training drops episodes whose subgoals cannot be recovered from the orchestrator's log or whose simulation diverged.
On each asset pool, the $\pi_{0.5}$ collected without the orchestrator trains on the episodes the frozen $\pi_{0.5}$ completed alone on its collection tasks, labeled with the task instruction.
On the catalog asset pool, we also relabel these episodes in two ways (Figure~\ref{fig:labels}).
The first labels every frame of an episode with the first subgoal the orchestrator gives at that episode's start, since no orchestrator ran in the episode to advance to a later subgoal.
In the second, the \emph{zero-shot rewrite}, the zero-shot Qwen3.8-27B rewrites the task instruction to name each object by its appearance in the images of the orchestrator's three cameras (front, external and wrist) at the episode's start (prompt in Sec.~\ref{sec:supp_prompts}). With this rewrite, we test whether the labels must use the orchestrator's own wording, which $\pi_{0.5}$ receives at deployment, or whether any sentence that names the objects by their appearance does as well.

\paragraph{Scripted demonstrations.}
A scripted demonstration takes the single subgoal the orchestrator planned for its task and start in the collection the demonstrations replace.
Starts whose plan had several subgoals get none.
\method keeps episodes on more of its collection tasks than the demonstrations cover, but with fewer frames (Table~\ref{tab:catalog_data}).
The \emph{shared-starts} demonstrations are those whose start also has a kept episode.
At these starts, the demonstrations and the kept episodes all succeed and differ only in who acted, the scripted expert or $\pi_{0.5}$.
Fine-tuning draws their frames so that each task's share of the draws equals its share of the kept episodes' frames at these starts.
We fine-tune a $\pi_{0.5}$ on only the kept episodes at these starts, for as many steps and with the same task proportions. This $\pi_{0.5}$ performs significantly better than the one fine-tuned on the shared-starts demonstrations, on RoboLab-Gen-243 (61.7\% against 46.5\%) and on RoboLab-120 without the orchestrator (Table~\ref{tab:ablation_recipe}).
At 15k steps, it has visited each frame less often than the one fine-tuned on the shared-starts demonstrations, and still performs significantly better in both settings.
The scripted expert acts through $\pi_{0.5}$'s action interface at the same 15\,Hz and is recorded by the same cameras; it moves the arm along straight lines in joint space to grasps and placements computed from the simulator's ground truth.
\method's kept episodes instead contain grasps $\pi_{0.5}$ completed from camera images.

\paragraph{Fine-tuning.}
Table~\ref{tab:recipes} lists the fine-tuning hyperparameters. We deploy the weights at the final step.
Steps, batch size, optimizer, moving average and learning rate all follow openpi's configuration for fine-tuning $\pi_{0.5}$-DROID, in which training ends before the cosine decay completes.
The DROID half is DROID~1.0.1 with openpi's idle filter.
Action normalization keeps the $\pi_{0.5}$-DROID statistics, and gripper targets are the binarized executed commands.

\begin{table*}[t]
\centering
\caption{\textbf{\method's $\pi_{0.5}$ significantly outperforms the conditioned variants on RoboLab-Gen-729 even with matched positives, where they have as many positive frames as \method's kept episodes contain, draw each as often as \method's self-bootstrapping draws a kept frame, and train for more steps.} \emph{Passes over positives}: how often training draws a positive frame in expectation, as often as any other simulation frame (\emph{Uniform}) or as self-bootstrapping on the same asset pool draws a kept frame.}
\label{tab:conditioned}
\footnotesize
\setlength{\tabcolsep}{4pt}
\begin{tabular}{@{}ll>{\raggedright\arraybackslash}p{102pt}lr@{}}
\toprule
 & \begin{tabular}[b]{@{}r@{}}Asset\\pool\end{tabular} & \begin{tabular}[b]{@{}r@{}}Positive\\frames\end{tabular} & \begin{tabular}[b]{@{}r@{}}Passes over\\positives\end{tabular} & \begin{tabular}[b]{@{}r@{}}Training\\steps\end{tabular} \\
\midrule
Outcome-conditioned & Catalog & Those of kept episodes & Uniform & 20k \\
Advantage-conditioned &  & Top by advantage in each task & As a kept frame of PAT's $\pi_{0.5}$ & 20k \\
Outcome-conditioned, matched positives &  & Those of kept episodes & As a kept frame of PAT's $\pi_{0.5}$ & 26k \\
Advantage-conditioned, matched positives &  & Top by advantage in each task, as many as kept frames & As a kept frame of PAT's $\pi_{0.5}$ & 26k \\
\midrule
Outcome-conditioned & Feasible & Those of kept episodes & Uniform & 20k \\
Advantage-conditioned &  & Top by advantage in each task & As a kept frame of the feasible-pool $\pi_{0.5}$ & 20k \\
\bottomrule
\end{tabular}
\end{table*}

\paragraph{Conditioned variants.}
The two conditioned variants follow RECAP~\cite{intelligence2025pi06}: the subgoal sentence of a simulation frame is followed by ``Advantage: positive'' or ``Advantage: negative''.
The indicator is left off on a fixed 30\% of these frames and on every DROID frame; at deployment every request carries ``Advantage: positive'', without classifier-free guidance.
Outcome-conditioned labels the frames of kept episodes positive and the frames $\pi_{0.5}$ acted in the other episodes negative.
For Advantage-conditioned, a value function $V$ predicts each step's undiscounted return under RECAP's reward.
In an episode $\tau$ of $T$ steps, with $H$ the step limit of a collection episode, the reward is
\begin{equation}
r_t=\begin{cases}-1, & t<T,\\ \phantom{-}0, & t=T,\ \tau\text{ kept},\\ -H, & t=T,\ \tau\text{ not kept},\end{cases}
\label{eq:reward}
\end{equation}
and the return is divided by twice the limit:
\begin{equation}
G_t=\frac{1}{2H}\sum_{t'=t}^{T}r_{t'}.
\label{eq:return}
\end{equation}
The value function reads the simulator state: the end effector, the gripper, the target relative to the end effector and to its container, subgoal progress, the nearest distractor and the elapsed fraction of the episode.
It is an MLP with three hidden layers of width 256 over RECAP's 201 return bins, trained with cross-entropy and cross-fitted over five folds of tasks, so no episode is valued by a model that saw its task.
A frame's advantage is the $n$-step estimate over one action chunk, $n=15$ steps (1\,s at 15\,Hz), with $V$ zero past step $T$:
\begin{equation}
A_t=\frac{1}{2H}\sum_{t'=t}^{\min(t+n-1,\,T)}r_{t'}+V_{t+n}-V_t.
\label{eq:advantage}
\end{equation}
Of each task's frames that $\pi_{0.5}$ acted in, the highest-advantage ones are positive and the rest negative (Table~\ref{tab:conditioned}).
Simulation frames are drawn with replacement.
Of the $S$ draws in training, frame $i$ receives in expectation
\begin{equation}
e_i=\begin{cases}P, & i\text{ positive},\\ (S-PN_{+})/N_{-}, & i\text{ negative},\end{cases}
\label{eq:draws}
\end{equation}
with $N_{+}$ positive and $N_{-}$ negative frames, where $P$ is a kept frame's expected number of draws when self-bootstrapping on the same asset pool trains the feasible-pool $\pi_{0.5}$ or \method's $\pi_{0.5}$.
With \emph{matched positives}, both variants have as many positive frames as \method's kept episodes: Outcome-conditioned keeps its labels and Advantage-conditioned raises its positive fraction per task. Both train longer to draw the negatives too (Table~\ref{tab:conditioned}) and draw each positive as often as \method's self-bootstrapping draws a kept frame (Eq.~\ref{eq:draws}); without matched positives, Outcome-conditioned draws it as often as any other simulation frame (\emph{Uniform}).

\paragraph{Selection without the simulator.}
To select kept episodes, we give the zero-shot Qwen3.8-27B the task instruction and the images of the orchestrator's three cameras (front, external and wrist) at the start and end of an episode.
It names the object the task refers to, states where that object is and what is on the destination, and answers whether the task succeeded (prompt in Sec.~\ref{sec:supp_prompts}).
Qwen3.8-27B's answer $\hat y(\tau)$ replaces the simulator's $y(\tau)$ in Eq.~\ref{eq:kept}.
On \method's collection, $\Pr[y=1\mid\hat y=1]=96.4\%$ and $\Pr[\hat y=1\mid y=1]=89.0\%$, and no object loses all of its successful episodes.
Collection and training are \method's, and no tool ran in any kept episode.

\subsection{Other self-bootstrapping rounds}
\begin{table*}[t]
\centering
\caption{\textbf{\method's MolmoSpaces, LIBERO and DOMINO rounds collect outside their evaluation sets and fill the other half of each batch with the fine-tuning data of their starting weights.}}
\label{tab:other_rounds}
\footnotesize
\setlength{\tabcolsep}{4pt}
\begin{tabular}{@{}l>{\raggedright\arraybackslash}p{20em}r>{\raggedright\arraybackslash}p{12em}@{}}
\toprule
 & \begin{tabular}[b]{@{}r@{}}Collection\\tasks\end{tabular} & \begin{tabular}[b]{@{}r@{}}Kept\\episodes\end{tabular} & \begin{tabular}[b]{@{}r@{}}Batch's other\\half\end{tabular} \\
\midrule
MolmoSpaces & Open and Close tasks in training-split houses & 1,069 & DROID \\
 & PAT's RoboLab collection tasks & 909 &  \\
LIBERO & New LIBERO-Plus instances perturbing the camera, initial state or sensor noise & 2,820 & LIBERO's training set \\
DOMINO & 200 starts of each task, from seeds outside the evaluation set & 1,330 & DOMINO's training set \\
\bottomrule
\end{tabular}
\end{table*}

The MolmoSpaces round collects on tasks MolmoSpaces' data generator samples and trains on its kept episodes and those of \method's RoboLab round (Table~\ref{tab:other_rounds}).
On MolmoSpaces, the EXIMO-style $\pi_{0.5}$ also trains on this round's kept episodes, labeled with their task instruction; the $\pi_{0.5}$ collected without the orchestrator does not.
The LIBERO round runs each of its collection instances once, and none is in either evaluation set.
As VoLo's released code adapts its planning prompt per benchmark, we adapt it in the LIBERO round and on LIBERO-Plus and LIBERO-MAX Lite: the orchestrator copies the task instruction verbatim as the single subgoal when it is executable as written and decomposes it only when it needs reasoning (Sec.~\ref{sec:supp_prompts}).
The DOMINO round uses the phrasings of DOMINO's training instructions and keeps the LoRA parameterization of DOMINO's released $\pi_{0.5}$ weights, with no moving average.

\subsection{Benchmarks and statistics}

\paragraph{Benchmarks.}
RoboVoLo's four suites are Common Sense, Memory, Complex References and World Knowledge.
MolmoSpaces evaluates Pick and Pick \& Place in procedurally generated houses and Open and Close in handcrafted ones.
LIBERO-MAX Lite's Base track runs the original task; its Dynamic track replays the system's own Base actions from the same state until the mid-execution scene change.
Simulation divergence counts as failure.

\paragraph{Statistics.}
Systems run identical starts and are paired by task and episode.
With one episode per task (LIBERO-Plus, each track of LIBERO-MAX Lite, RoboLab-Gen-243 and RoboLab-Gen-729) and on DOMINO, the test is McNemar's exact test over paired episodes.
RoboLab-120 with three episodes per task runs the exact sign test over tasks: the system with more successes in a task's episodes wins that task, and tied tasks do not count.
RoboLab-120 with ten episodes per task, RoboVoLo, Robolab-Vague and the three LADDER suites run a paired permutation test, as VoLo does, on the per-task difference in success rate, flipping the sign of each task's difference at random; MolmoSpaces runs it on the per-house difference. \emph{Combined} runs it over the tasks of RoboVoLo, Robolab-Vague and RoboLab-120 together, a Robolab-Vague task and the RoboLab-120 task in the same scene counting as one.
Paired comparisons of a per-task mean or count also run this permutation test on their per-task difference: mean seconds per orchestrator call on the \emph{Same server} rows, mean output tokens per call, and the number of restored states of Sec.~\ref{sec:supp_failures} from which the task is completed.
The comparison by object on RoboLab-Gen-729 takes the difference per object, and the one on MolmoSpaces' \emph{Average} per house, a house's sign flipping together in every task in that house.
Comparisons without pairs run Fisher's exact test on success counts: rows copied from other sources, and \emph{Recovery}, whose episodes with a failure differ between systems.
The comparisons of which object $\pi_{0.5}$ lifts first (Sec.~\ref{sec:supp_grasp} and Sec.~\ref{sec:supp_recipe}) are paired by task as well, but their shares pool a number of subgoals or episodes that differs between tasks. Their permutation test therefore swaps the two systems' episodes within each task and recomputes the shares instead of flipping the sign of a per-task difference.
We write \emph{comparable} where the test detects no difference in any column.
Confidence intervals are 95\% BCa bootstrap intervals of the success-rate difference over 10,000 task resamples.
A figure's \emph{Difference} panel draws the difference of two of its bars with this interval. We treat the real-robot episodes of Sec.~\ref{sec:supp_real} as unpaired, and their interval is Newcombe's 95\% score interval for two independent proportions.

\subsection{Prompts}
\label{sec:supp_prompts}
\newenvironment{promptbox}{\par\smallskip\begingroup\fontencoding{T1}\fontfamily{pcr}\fontsize{7.5}{9}\selectfont\raggedright\setlength{\parindent}{0pt}}{\par\endgroup\smallskip}

Italics stand for the inserted images and text.

\paragraph{Success check.}
To select kept episodes without the simulator, we give the zero-shot Qwen3.8-27B the system prompt
\begin{promptbox}
You are checking whether a robot arm has finished a tabletop pick-and-place task.\par
\smallskip\par
You receive two sets of images from the same cameras:\par
- BEFORE images: the scene at the start of the episode.\par
- NOW images: the scene at the end of the episode.\par
\smallskip\par
Work through these steps:\par
1. From the task and the BEFORE images, identify the target object the task names and the destination. Several objects can look alike (cans, jugs, blocks of a similar colour); read labels, size and shape, and say which one the task means.\par
2. Find that same object in the NOW images and say where it is.\par
3. Say which objects are in or on the destination in the NOW images, and whether one of them is the target object rather than a look-alike.\par
\smallskip\par
The task is a success only if the target object itself is in or on the destination in the NOW images. It is not a success if a different object was moved there, if the target object is still where it was in the BEFORE images, if it lies beside the destination, or if you cannot find it in or on the destination in any view.\par
\smallskip\par
Reply with one JSON object and nothing else:\par
\{\textquotedbl{}target\textquotedbl{}: \textquotedbl{}\textless{}the target object, by its visual features\textgreater{}\textquotedbl{}, \textquotedbl{}target\_now\textquotedbl{}: \textquotedbl{}\textless{}where the target object is NOW\textgreater{}\textquotedbl{}, \textquotedbl{}at\_destination\textquotedbl{}: \textquotedbl{}\textless{}what is in or on the destination NOW\textgreater{}\textquotedbl{}, \textquotedbl{}success\textquotedbl{}: true or false\}
\end{promptbox}
\noindent and one user message, with the start images under BEFORE and the end images under NOW:
\begin{promptbox}
BEFORE \textemdash{} Front camera (scene at episode start): {\rmfamily\itshape image}\par
BEFORE \textemdash{} External camera: {\rmfamily\itshape image}\par
BEFORE \textemdash{} Wrist camera: {\rmfamily\itshape image}\par
NOW \textemdash{} Front camera (current scene): {\rmfamily\itshape image}\par
NOW \textemdash{} External camera: {\rmfamily\itshape image}\par
NOW \textemdash{} Wrist camera: {\rmfamily\itshape image}\par
Task: \textquotedbl{}{\rmfamily\itshape task instruction}\textquotedbl{}\par
\smallskip\par
Is the task a success in the NOW images?
\end{promptbox}
We decode greedily with thinking disabled and at most 512 new tokens. $\hat y(\tau)=1$ when the reply parses as a JSON object whose \texttt{success} is true.
On the real robot (Sec.~\ref{sec:supp_real}), the system prompt is the same, the user message holds the images of the top and wrist cameras, labeled External camera and Wrist camera, and one subgoal as the task.

\paragraph{Zero-shot rewrite.}
For the zero-shot rewrite labels, the zero-shot Qwen3.8-27B receives one user message, followed by the three images at the episode's start.
\begin{promptbox}
You have 3 camera views of a robot arm's workspace at the start of a task.\par
{\rmfamily\itshape one line per image naming its camera}\par
\smallskip\par
Task instruction: \textquotedbl{}{\rmfamily\itshape task instruction}\textquotedbl{}\par
Rewrite the instruction as one sentence that refers to each object it mentions by how that object looks in the images (for example its color, material or shape), so that each object can be told apart from the other objects in the scene. Keep the meaning of the instruction unchanged and do not add steps. Reply with the rewritten sentence only.
\end{promptbox}
We decode greedily with thinking disabled and at most 96 new tokens, and the reply is the label.

\paragraph{Planning prompt on LIBERO.}
$\pi_{0.5}$-LIBERO was trained on LIBERO's own instructions and can fail on a reworded one, so the LIBERO planning prompt tells the orchestrator to copy an instruction if executable as written and decompose it only when it needs reasoning. Its naming and copying rules:
\begin{promptbox}
- \textasteriskcentered{}\textasteriskcentered{}Naming.\textasteriskcentered{}\textasteriskcentered{} Use the original instruction's object names by default. Only expand to a more specific descriptor (e.g. \textquotedbl{}the red cola\textquotedbl{}) when the scene contains multiple visually-similar candidates that the original name cannot distinguish.\par
- \textasteriskcentered{}\textasteriskcentered{}Copy the instruction when it is already a robot command.\textasteriskcentered{}\textasteriskcentered{} Emit the original instruction verbatim as the only subgoal (\textasciigrave{}ordered: false\textasciigrave{}) only if it already reads as a command the robot can execute literally: it names each object to move and where to put it (or names the one thing to open, close or turn on), and nothing in it has to be worked out: no reference to how things were earlier, no \textquotedbl{}correct\textquotedbl{}, \textquotedbl{}appropriate\textquotedbl{}, \textquotedbl{}missing\textquotedbl{} or superlative choice, no arrangement to rearrange (swap, reverse, rotate, sort, restack). Polite or wordy phrasing and commands naming several objects (e.g. \textquotedbl{}put both the cup and the spoon in the tray\textquotedbl{}) still count as literal. Otherwise decompose as usual.
\end{promptbox}

\paragraph{Planning prompt on the real robot.}
On the real robot (Sec.~\ref{sec:supp_real}), we add this text to VoLo's planning prompt.
\begin{promptbox}
The robot can execute only the following instructions:\par
- Put the blue cube on the white box.\par
- Put the blue cube on the table.\par
- Put the blue cube on the plate.\par
- Put the orange cube on the white box.\par
- Put the orange cube on the table.\par
- Put the orange cube on the plate.\par
- Put the pink cube on the white box.\par
- Put the pink cube on the table.\par
- Put the pink cube on the plate.\par
- Put the blue cube on the orange cube.\par
- Put the blue cube on the pink cube.\par
- Put the orange cube on the blue cube.\par
- Put the orange cube on the pink cube.\par
- Put the pink cube on the blue cube.\par
- Put the pink cube on the orange cube.\par
Every subgoal must be exactly one of these, copied word for word including the final period, and move exactly one cube.
\end{promptbox}

\section{Self-bootstrapping variants}
\label{sec:supp_recipe}
\begin{table*}[t]
\centering
\caption{\textbf{The feasible-pool $\pi_{0.5}$ significantly outperforms its variants that follow prior work and the EXIMO-style $\pi_{0.5}$, each in at least one column. On the catalog asset pool, \method's $\pi_{0.5}$ significantly outperforms its outcome- and advantage-conditioned variants with matched positives, its variants on scripted demonstrations and its variant that also trains on the $\pi_{0.5}$ steps of the successes where a tool ran, each in at least one column.} Success rate (\%). Each pool's rows change the training data of its last row; \emph{shared starts}: only the starts with both a scripted demonstration and a kept episode; \emph{Plus successes where a tool ran}: adds the $\pi_{0.5}$ steps of the successes where a tool ran; \emph{$\pi_{0.5}$ only}: successes with every action from $\pi_{0.5}$. Bold, underline: best, second best within each pool; --: not reported.}
\label{tab:ablation_recipe}
\footnotesize
\setlength{\tabcolsep}{4pt}
\begin{tabular}{lcccccccc}
\toprule
& \multicolumn{1}{c}{VoLo Full} & \multicolumn{1}{c}{No orchestrator} & \multicolumn{4}{c}{\begin{tabular}[b]{@{}c@{}}VoLo Full,\\three episodes per task\end{tabular}} & \multicolumn{2}{c}{\begin{tabular}[b]{@{}c@{}}VoLo Full,\\RoboLab-Gen-729\end{tabular}} \\
\cmidrule(lr){2-2}\cmidrule(lr){3-3}\cmidrule(lr){4-7}\cmidrule(lr){8-9}
VLA & \begin{tabular}[b]{@{}c@{}}RoboLab-\\Gen-243\end{tabular} & \begin{tabular}[b]{@{}c@{}}RoboLab-\\120\end{tabular} & RoboVoLo & \begin{tabular}[b]{@{}c@{}}Robolab-\\Vague\end{tabular} & \begin{tabular}[b]{@{}c@{}}RoboLab-\\120\end{tabular} & Combined & Success & $\pi_{0.5}$ only \\
\midrule
Frozen $\pi_{0.5}$ & 51.9 & 23.9 & 31.0 & 25.0 & 26.4 & 27.5 & 59.1 & 52.4 \\
DROID only & 42.4 & 20.3 & 21.4 & 21.9 & 21.4 & 21.6 & -- & -- \\
\midrule
\multicolumn{9}{l}{\textit{Feasible asset pool}} \\
Outcome-conditioned & 58.4 & 20.3 & -- & -- & -- & -- & -- & -- \\
Advantage-conditioned & 60.5 & -- & \underline{33.6} & 23.6 & 25.3 & 27.6 & 66.0 & 59.9 \\
Scripted demonstrations & 42.8 & 10.3 & -- & -- & -- & -- & -- & -- \\
Collected without the orchestrator & 63.0 & 27.8 & 30.4 & 24.2 & 26.1 & 27.0 & 63.1 & 53.6 \\
Kept by Qwen3.8-27B & \textbf{69.1} & 25.8 & \textbf{34.4} & 26.7 & 28.6 & \underline{30.0} & 67.1 & \underline{63.1} \\
EXIMO-style $\pi_{0.5}$ & 65.0 & \underline{28.9} & 32.3 & \underline{26.9} & \underline{29.7} & 29.7 & \underline{68.3} & 59.8 \\
\rowcolor[HTML]{FDF0EB}Feasible-pool $\pi_{0.5}$ & \underline{66.7} & \textbf{30.3} & 32.8 & \textbf{31.9} & \textbf{31.9} & \textbf{32.2} & \textbf{70.0} & \textbf{65.0} \\
\midrule
\multicolumn{9}{l}{\textit{Catalog asset pool}} \\
Outcome-conditioned, matched positives & 60.1 & -- & -- & -- & -- & -- & 61.2 & 54.6 \\
Advantage-conditioned, matched positives & 60.1 & -- & -- & -- & -- & -- & \underline{62.7} & \underline{55.3} \\
Scripted demonstrations & 46.5 & 14.4 & 16.9 & 11.7 & 14.4 & 14.4 & -- & -- \\
Scripted demonstrations, shared starts & 46.5 & 14.7 & -- & -- & -- & -- & -- & -- \\
PAT's $\pi_{0.5}$, shared starts & 61.7 & \underline{28.9} & -- & -- & -- & -- & -- & -- \\
PAT's $\pi_{0.5}$, shared starts, 15k steps & \underline{63.4} & 24.2 & -- & -- & -- & -- & -- & -- \\
Plus successes where a tool ran & 59.7 & 25.3 & -- & -- & -- & -- & -- & -- \\
\rowcolor[HTML]{FDF0EB}Kept by Qwen3.8-27B & 59.7 & 26.7 & \underline{32.8} & \underline{24.4} & \underline{28.9} & \underline{28.8} & -- & -- \\
\rowcolor[HTML]{FDF0EB}\method's $\pi_{0.5}$ & \textbf{65.0} & \textbf{31.9} & \textbf{33.9} & \textbf{28.6} & \textbf{33.3} & \textbf{32.0} & \textbf{67.1} & \textbf{61.6} \\
\bottomrule
\end{tabular}
\end{table*}

\begin{table*}[t]
\centering
\caption{\textbf{\method significantly outperforms its $\pi_{0.5}$ without the orchestrator on RoboVoLo, Robolab-Vague and MolmoSpaces' Pick. \method or the \emph{\method, feasible-pool $\pi_{0.5}$} row achieves the highest success rate in every column under \emph{RoboLab}, \emph{LADDER} and \emph{MolmoSpaces}, and the \emph{\method, feasible-pool $\pi_{0.5}$} row significantly outperforms the \emph{EXIMO-style $\pi_{0.5}$, VoLo Full} row on MolmoSpaces' Pick.} Success rate (\%); \emph{VoLo Full} runs the distilled orchestrator. \emph{LIBERO-only}: $\pi_{0.5}$ trained from \method's starting weights for as many steps as \method's, on LIBERO's training set only. On MolmoSpaces, each $\pi_{0.5}$ also trains on kept MolmoSpaces episodes. Bold, underline: best, second best; --: not reported.}
\label{tab:ablation_further}
\footnotesize
\setlength{\tabcolsep}{2.9pt}
\begin{tabular}{lccccccccc}
\toprule
& \multicolumn{3}{c}{RoboLab} & \multicolumn{1}{c}{LADDER} & \multicolumn{2}{c}{MolmoSpaces} & \multicolumn{1}{c}{\begin{tabular}[b]{@{}c@{}}LIBERO-\\Plus\end{tabular}} & \multicolumn{2}{c}{\begin{tabular}[b]{@{}c@{}}LIBERO-\\MAX Lite\end{tabular}} \\
\cmidrule(lr){2-4}\cmidrule(lr){5-5}\cmidrule(lr){6-7}\cmidrule(lr){8-8}\cmidrule(lr){9-10}
System & RoboVoLo & \begin{tabular}[b]{@{}c@{}}Robolab-\\Vague\end{tabular} & \begin{tabular}[b]{@{}c@{}}RoboLab-\\120\end{tabular} & \begin{tabular}[b]{@{}c@{}}RoboLab-\\Long\end{tabular} & Pick & \begin{tabular}[b]{@{}c@{}}Pick \&\\Place\end{tabular} & All & Base & Dynamic \\
\midrule
EXIMO-style $\pi_{0.5}$, no orchestrator & 16.9 & 20.0 & 28.9 & 20.5 & 44.2 & 22.5 & \textbf{86.7} & 81.3 & 67.9 \\
EXIMO-style $\pi_{0.5}$, VoLo Full & 32.3 & 26.9 & 29.7 & 26.7 & \underline{46.3} & 28.1 & \underline{86.2} & \textbf{82.5} & 66.9 \\
LIBERO-only, VoLo Full & -- & -- & -- & -- & -- & -- & 83.6 & 78.8 & 63.9 \\
PAT's $\pi_{0.5}$, zero-shot Qwen3.8-27B & 29.4 & 23.6 & -- & 23.9 & 44.5 & 15.6 & -- & -- & -- \\
\rowcolor[HTML]{FDF0EB}PAT's $\pi_{0.5}$, no orchestrator & 14.3 & 19.4 & \underline{31.9} & 19.6 & 41.5 & 27.0 & 86.1 & \underline{82.4} & \textbf{70.5} \\
\rowcolor[HTML]{FDF0EB}PAT, feasible-pool $\pi_{0.5}$ & \underline{32.8} & \textbf{31.9} & \underline{31.9} & \textbf{30.1} & \textbf{51.7} & \textbf{31.3} & -- & -- & -- \\
\rowcolor[HTML]{FDF0EB}PAT & \textbf{33.9} & \underline{28.6} & \textbf{33.3} & \underline{27.3} & 46.1 & \underline{28.8} & \underline{86.2} & 82.0 & \underline{69.8} \\
\bottomrule
\end{tabular}
\end{table*}

\begin{figure*}[t]
\centering
\includegraphics[width=\textwidth]{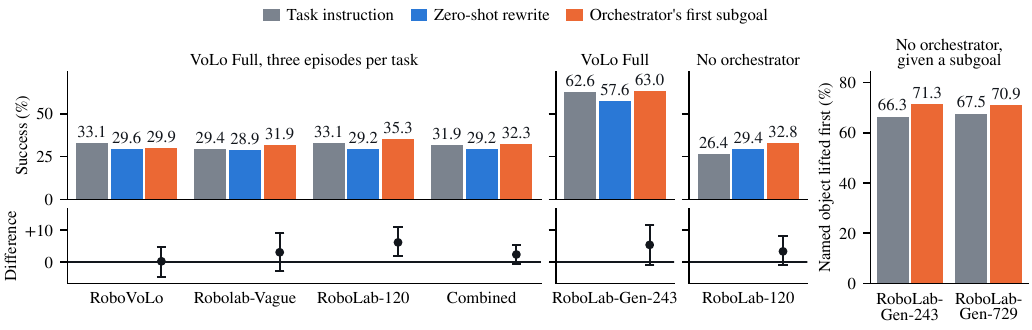}
\caption{\textbf{The orchestrator's first subgoal outperforms the other labels on \emph{Combined}. \method's $\pi_{0.5}$ lifts the named object first significantly more often than its variant with instruction labels.} Left: catalog asset pool episodes collected without the orchestrator, relabeled; \emph{Combined}: its panel's benchmarks; \emph{Difference}: first subgoal minus rewrite with its interval, on \emph{Combined} the mean over tasks. Right: among episodes with a lift, \method's $\pi_{0.5}$ in first-subgoal color; RoboLab-Gen-243 also pools runs naming another object.}
\label{fig:labels}
\end{figure*}

\begin{figure}[t]
\centering
\includegraphics[width=\columnwidth]{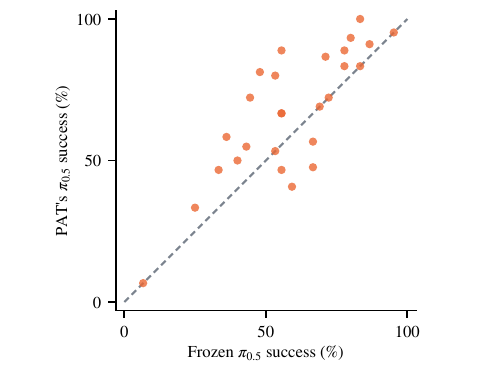}
\caption{\textbf{On RoboLab-Gen-729, \method's $\pi_{0.5}$ outperforms the frozen $\pi_{0.5}$ on most target objects, and significantly so compared object by object.} One point per object: its success rate in VoLo Full over the tasks that move it, with each $\pi_{0.5}$. Points above the dashed line are objects where \method's $\pi_{0.5}$ succeeds more often.}
\label{fig:objects_729}
\end{figure}

\begin{figure*}[t]
\centering
\includegraphics[width=\textwidth]{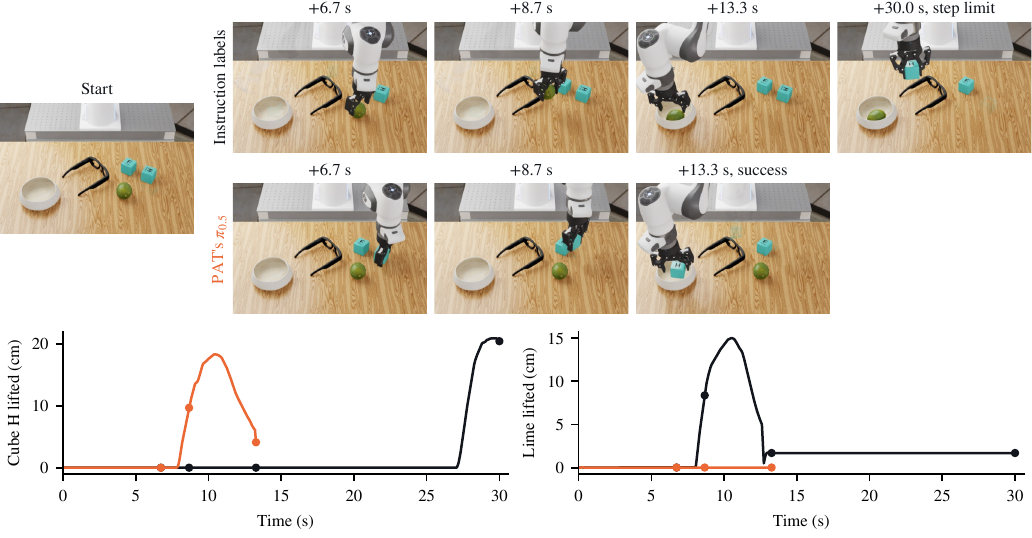}
\caption{\textbf{Given the same subgoal, \method's $\pi_{0.5}$ first lifts the named cube, and its variant with \emph{Instruction labels} the lime beside it.} Both $\pi_{0.5}$, trained on the catalog asset pool, run from one RoboLab-Gen-243 start without the orchestrator, given \emph{Place the teal cube marked H into the white serving bowl}. Top: front-camera images headed by elapsed time, the last also by the outcome. Bottom: lift heights of cube H and of the lime, colored by $\pi_{0.5}$; dots mark the images.}
\label{fig:lift_first}
\end{figure*}

\subsection{Feasible asset pool}
The feasible-pool $\pi_{0.5}$ collects on as many tasks as \method's, drawn from the feasible asset pool only: it and the EXIMO-style $\pi_{0.5}$ train on the same kept episodes and differ only in their labels.
The feasible asset pool admits an object or container by the frozen $\pi_{0.5}$'s success with it in episodes on RoboVoLo and Robolab-Vague and for distillation (Eq.~\ref{eq:pool}), whereas \method's catalog asset pool takes RoboLab's catalog by geometry alone. So that no evaluation episode selects the objects it trains on, \method's $\pi_{0.5}$ trains on the catalog asset pool.
On RoboLab-Gen-243, the feasible-pool $\pi_{0.5}$ outperforms its variant that also trains on the $\pi_{0.5}$ steps of the successes where a tool ran (66.7\% against 63.4\%).
The feasible-asset-pool block of Table~\ref{tab:ablation_recipe} holds further variants of the feasible-pool $\pi_{0.5}$, each changing its training data.

\paragraph{Episodes kept by Qwen3.8-27B.}
On the feasible asset pool, the $\pi_{0.5}$ trained on the episodes kept by Qwen3.8-27B achieves performance comparable to the feasible-pool $\pi_{0.5}$, whose episodes the simulator selects, and significantly outperforms the frozen $\pi_{0.5}$ on RoboLab-Gen-243 and in both RoboLab-Gen-729 columns.

\paragraph{Without DROID.}
A variant of the feasible-pool $\pi_{0.5}$ trains on simulation frames only, and we evaluate it at step 10k of its training run, where it has seen as many simulation frames as the feasible-pool $\pi_{0.5}$.
On RoboLab-120 without the orchestrator, the DROID half matters: the feasible-pool $\pi_{0.5}$ significantly outperforms it (30.3\% against 20.6\%).
\method (frozen VLA) significantly outperforms the agent with the DROID-only $\pi_{0.5}$ on RoboLab-Gen-243 when that $\pi_{0.5}$ trains for as many steps as the feasible-pool $\pi_{0.5}$. It also does so when we evaluate that $\pi_{0.5}$ at step 10k of the same training run, where it has seen as many DROID frames as the feasible-pool $\pi_{0.5}$ (51.9\% against 42.0\%).

\subsection{Catalog asset pool}
\method, whose $\pi_{0.5}$ trains on the catalog asset pool, outperforms that $\pi_{0.5}$ without the orchestrator on RoboLab-Long (27.3\% against 19.6\%; Table~\ref{tab:ablation_further}) and on RoboLab-120.
In VoLo Full on RoboLab-Gen-729, \method's $\pi_{0.5}$ outperforms the frozen $\pi_{0.5}$ on most target objects, and significantly so compared by object (Figure~\ref{fig:objects_729}).

\paragraph{Matched positives.}
\method's $\pi_{0.5}$ significantly outperforms the conditioned variants with matched positives in both RoboLab-Gen-729 columns (61.6\% against 54.6\% and 55.3\% in the \emph{$\pi_{0.5}$ only} column) and outperforms them on RoboLab-Gen-243 (65.0\% against 60.1\% each; Table~\ref{tab:ablation_recipe}).

\paragraph{Labels.}
On the catalog asset pool, labeling the episodes the frozen $\pi_{0.5}$ completed alone with the orchestrator's first subgoal yields a $\pi_{0.5}$ that significantly outperforms one fine-tuned on them labeled with the task instruction, in VoLo Full on MolmoSpaces' Pick (47.0\% against 38.8\%; Table~\ref{tab:molmo_tasks}).
In VoLo Full with three episodes per task, the $\pi_{0.5}$ labeled with the first subgoal also outperforms one fine-tuned on the same episodes labeled with the zero-shot rewrite on RoboVoLo, Robolab-Vague and RoboLab-120 combined, and significantly on RoboLab-120 (Figure~\ref{fig:labels}).

\paragraph{Instruction labels.}
Given a subgoal without the orchestrator, \method's $\pi_{0.5}$ lifts the object the subgoal names first significantly more often than its variant with \emph{instruction labels}, over both runs of each task and in the episodes where $\pi_{0.5}$ lifts an object (Figure~\ref{fig:labels}). We give the subgoal directly to \method's $\pi_{0.5}$ and to this variant, fine-tuned on \method's kept catalog-pool episodes labeled with their task instruction.
We use the tasks where, at the start of \method's episode, the orchestrator gives a single subgoal that names the task's target object without describing its position. We run each of 192 such RoboLab-Gen-243 tasks twice: with the orchestrator's first subgoal, and with that subgoal's object phrase replaced by the orchestrator's phrase for another object in the scene, the one its first subgoals use most often on the tasks that target that object.
\method's $\pi_{0.5}$ again lifts the named object first significantly more often on the 635 such RoboLab-Gen-729 tasks, which we run once each with the orchestrator's first subgoal.
Given the orchestrator's first subgoal in the RoboLab-Gen-243 task of Figure~\ref{fig:lift_first}, \method's $\pi_{0.5}$ first lifts the cube the subgoal names and the other $\pi_{0.5}$ first lifts the lime beside it. Of the RoboLab-Gen-243 tasks where \method's $\pi_{0.5}$ first lifts the named object and the other first lifts another, this task is where the two first lifts are closest in time.

\paragraph{Successes where a tool ran.}
Without the orchestrator on RoboLab-120, \method's $\pi_{0.5}$ significantly outperforms its variant that also trains on the $\pi_{0.5}$ steps of the successes where a tool ran (31.9\% against 25.3\%; Table~\ref{tab:ablation_recipe}).
\paragraph{Scripted demonstrations.}
In VoLo Full with three episodes per task, \method's $\pi_{0.5}$ significantly outperforms the $\pi_{0.5}$ fine-tuned on all scripted demonstrations of \method's collection tasks, on each RoboLab simulator benchmark (32.0\% against 14.4\% combined; Table~\ref{tab:ablation_recipe}).
In the first subgoal of each RoboLab-Gen-243 episode in VoLo Full, \method's $\pi_{0.5}$ lifts an object significantly more often than the $\pi_{0.5}$ fine-tuned on all scripted demonstrations (87.6\% against 63.7\%), which lifts one significantly less often than the frozen $\pi_{0.5}$.
In these subgoals, lifts by the $\pi_{0.5}$ fine-tuned on all scripted demonstrations are significantly more often of the named object than those of the frozen $\pi_{0.5}$ (80.5\% against 67.2\%) and of \method's $\pi_{0.5}$: the demonstrations teach which object to reach, but not how to grasp it.

\paragraph{The VLA's original data only.}
In VoLo Full with three episodes per task, \method's $\pi_{0.5}$ also significantly outperforms the DROID-only $\pi_{0.5}$ on each RoboLab simulator benchmark (32.0\% against 21.6\% combined; Table~\ref{tab:ablation_recipe}).
On LIBERO-MAX Lite's Base track, \method outperforms the agent whose $\pi_{0.5}$ trains on only LIBERO's training set (Table~\ref{tab:ablation_further}).

\paragraph{Episodes kept by Qwen3.8-27B.}
On the catalog asset pool, the $\pi_{0.5}$ trained on the episodes Qwen3.8-27B keeps achieves performance comparable to \method's $\pi_{0.5}$ in VoLo Full with three episodes per task (Table~\ref{tab:ablation_recipe}).

\section{Distillation variants and data subsets}
\label{sec:supp_scale}
\begin{figure}[t]
\centering
\includegraphics[width=\columnwidth]{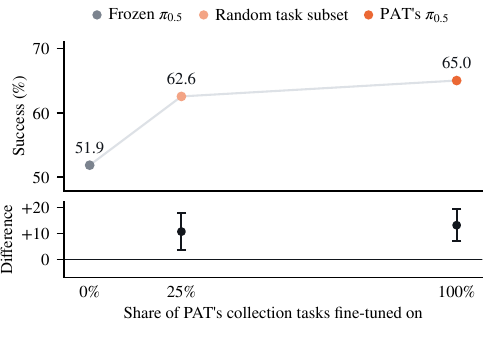}
\caption{\textbf{Fine-tuned on the kept episodes of a random quarter of \method's collection tasks, $\pi_{0.5}$ significantly outperforms the frozen $\pi_{0.5}$.} Success rate (\%) in VoLo Full on RoboLab-Gen-243 against the share of \method's collection tasks whose kept episodes $\pi_{0.5}$ is fine-tuned on: none for the frozen $\pi_{0.5}$, all for \method's, and a random subset otherwise. \emph{Difference}: each fine-tuned $\pi_{0.5}$ minus the frozen one, in percentage points with its confidence interval.}
\label{fig:data_size}
\end{figure}

\begin{table}[t]
\centering
\caption{\textbf{Our orchestrator, distilled into Qwen3.8-27B with LoRA, outperforms the one distilled without the episodes where we drop or move objects. It also outperforms the one distilled into Qwen3.5-9B, significantly on RoboVoLo. The orchestrator distilled into Qwen3.5-9B significantly outperforms the zero-shot Qwen3.5-9B on RoboVoLo and Robolab-Vague. Inkling-2-Mini distilled the same way significantly outperforms the zero-shot Inkling-2-Mini without thinking or DSpark.} Success rate (\%). \emph{distilled}: on GPT-5.5's calls with our distillation recipe; \emph{no interference data}: without the episodes where we drop or move objects; \emph{Unseen}: the Robolab-Vague tasks unused for distillation. Bold, underline: best, second best.}
\label{tab:distill_variants}
\footnotesize
\setlength{\tabcolsep}{0.5pt}
\begin{tabular}{lccc}
\toprule
& \multicolumn{3}{c}{\begin{tabular}[b]{@{}c@{}}VoLo Full,\\frozen $\pi_{0.5}$\end{tabular}} \\
\cmidrule(lr){2-4}
Orchestrator & RoboVoLo & \begin{tabular}[b]{@{}c@{}}Robolab-\\Vague\end{tabular} & Unseen \\
\midrule
Qwen3.5-9B, zero-shot & 11.1 & 6.7 & 4.2 \\
Inkling-2-Mini, zero-shot & 14.6 & 8.1 & 8.4 \\
Inkling-2-Mini, zero-shot, DSpark & 15.1 & 9.7 & 10.3 \\
\rowcolor[HTML]{FDF0EB}Inkling-2-Mini, distilled & \underline{28.3} & \underline{22.5} & 16.9 \\
\rowcolor[HTML]{FDF0EB}Qwen3.8-27B, distilled, no interference data & 28.0 & \underline{22.5} & \underline{18.4} \\
\rowcolor[HTML]{FDF0EB}Qwen3.5-9B, distilled & 24.9 & \underline{22.5} & 17.2 \\
\rowcolor[HTML]{FDF0EB}Qwen3.8-27B, distilled & \textbf{31.0} & \textbf{25.0} & \textbf{18.8} \\
\bottomrule
\end{tabular}
\end{table}

\paragraph{Distillation variants.}
With the frozen $\pi_{0.5}$, our orchestrator outperforms one distilled without the episodes where we drop or move objects (28\% of the calls in Sec.~\ref{sec:supp_distill}) on RoboVoLo and on Robolab-Vague (Table~\ref{tab:distill_variants}).
Our distillation recipe also extends to the smaller Qwen3.5-9B and to Inkling-2-Mini, a different architecture (Sec.~\ref{sec:supp_distill}).
Distilled on the same calls as our orchestrator, Qwen3.5-9B significantly outperforms its zero-shot counterpart on RoboVoLo and Robolab-Vague (24.9\% against 11.1\% on RoboVoLo; Table~\ref{tab:distill_variants}) and answers a call significantly faster than it (Table~\ref{tab:speed}).
The distilled Inkling-2-Mini significantly outperforms the zero-shot Inkling-2-Mini on RoboVoLo, Robolab-Vague and the Robolab-Vague tasks unused for distillation (28.3\% against 14.6\% on RoboVoLo).
Our orchestrator significantly outperforms the distilled Qwen3.5-9B on RoboVoLo and the zero-shot Inkling-2-Mini on RoboVoLo and Robolab-Vague (31.0\% against 14.6\% on RoboVoLo), and outperforms the distilled Inkling-2-Mini on both.
The zero-shot Inkling-2-Mini achieves comparable success rates with and without DSpark\footnote{\href{https://arxiv.org/abs/2607.05147}{\nolinkurl{arxiv.org/abs/2607.05147}}}, the speculative-decoding drafter released with the model's weights (Table~\ref{tab:distill_variants}).

\paragraph{Random task subset.}
Fine-tuned with \method's recipe on kept episodes of a random quarter of \method's collection tasks, $\pi_{0.5}$ significantly outperforms the frozen one in VoLo Full on RoboLab-Gen-243 (62.6\% against 51.9\%; Figure~\ref{fig:data_size}).

\section{Generated multi-goal tasks}
\label{sec:supp_multigoal}
\begin{table*}[t]
\centering
\caption{\textbf{\method's $\pi_{0.5}$ and its \emph{Plus multi-goal tasks} variant both significantly outperform the frozen $\pi_{0.5}$ on \emph{Combined}.} Success rate (\%); \emph{VoLo Full} runs the distilled orchestrator. \emph{Plus multi-goal tasks}: \method's recipe on its kept episodes and those of the multi-goal tasks; \emph{Combined} counts RoboVoLo, Robolab-Vague and RoboLab-120 together. Bold, underline: best, second best.}
\label{tab:multigoal}
\footnotesize
\setlength{\tabcolsep}{4pt}
\begin{tabular}{lccccc}
\toprule
& \multicolumn{4}{c}{\begin{tabular}[b]{@{}c@{}}VoLo Full,\\three episodes per task\end{tabular}} & \multicolumn{1}{c}{VoLo Full} \\
\cmidrule(lr){2-5}\cmidrule(lr){6-6}
VLA & RoboVoLo & \begin{tabular}[b]{@{}c@{}}Robolab-\\Vague\end{tabular} & \begin{tabular}[b]{@{}c@{}}RoboLab-\\120\end{tabular} & Combined & \begin{tabular}[b]{@{}c@{}}RoboLab-\\Long\end{tabular} \\
\midrule
Frozen $\pi_{0.5}$ & 31.0 & 25.0 & 26.4 & 27.5 & 26.1 \\
\rowcolor[HTML]{FDF0EB}Plus multi-goal tasks & \textbf{35.2} & \textbf{31.4} & \underline{28.9} & \underline{31.9} & \textbf{29.0} \\
\rowcolor[HTML]{FDF0EB}\method's $\pi_{0.5}$ & \underline{33.9} & \underline{28.6} & \textbf{33.3} & \textbf{32.0} & \underline{27.3} \\
\bottomrule
\end{tabular}
\end{table*}

\begin{figure}[t]
\centering
\includegraphics[width=\columnwidth]{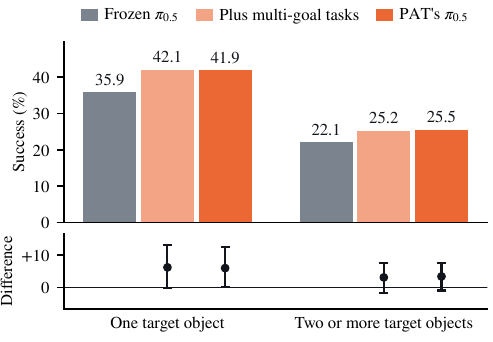}
\caption{\textbf{\method's $\pi_{0.5}$ outperforms the frozen $\pi_{0.5}$ whether a task moves one target object or more. So does its \emph{Plus multi-goal tasks} variant.} Success rate (\%) in VoLo Full with three episodes per task on RoboVoLo, Robolab-Vague and RoboLab-120 together. \emph{Difference}: each fine-tuned $\pi_{0.5}$ minus the frozen one, in percentage points with its confidence interval.}
\label{fig:multigoal_objects}
\end{figure}

\method's $\pi_{0.5}$ and its variant that also trains on the kept episodes of multi-goal tasks (\emph{Plus multi-goal tasks}) both significantly outperform the frozen $\pi_{0.5}$ on the RoboLab simulator benchmarks combined, and outperform it on each benchmark of Table~\ref{tab:multigoal}. On the combined benchmarks, both also outperform it on evaluation tasks with one target object and with two or more (Figure~\ref{fig:multigoal_objects}).
This variant adds to \method's 909 kept episodes those of 200 generated multi-goal tasks, each copying a RoboVoLo task's numbers of objects, containers and target objects.
We collect five episodes on each of these tasks, otherwise as \method does, keep 104 by the rule of Eq.~\ref{eq:kept}, unchanged for episodes with several subgoals (the episode succeeds and no tool ran), and fine-tune $\pi_{0.5}$ on both sets of kept episodes with \method's recipe and step count.

\section{Real-robot evaluation}
\label{sec:supp_real}

We evaluate \method on the right arm of a dual-arm UR3 with a top camera and a wrist camera.
Self-bootstrapping trains on episodes from the robot, so we need two evaluations. In the first evaluation, \method (frozen VLA) runs, and its successful episodes are the data we fine-tune $\pi_{0.5}$ on. In the second evaluation, \method (frozen VLA) and \method with the fine-tuned $\pi_{0.5}$ run in random order, with the operator unaware of which system is running.
Each step of the three tasks puts one cube on a destination (Table~\ref{tab:real_robot_protocol}). On the held-out two-step task, we collect no episode for self-bootstrapping.
Here, the frozen $\pi_{0.5}$, the starting weights of self-bootstrapping, is openpi's released $\pi_{0.5}$ base weights after we fine-tune them on teleoperated episodes that each put one cube on a destination.
We use the distilled orchestrator from the simulation experiments, with its weights unchanged. Its planning prompt lists the instructions of the teleoperated episodes and asks that each subgoal be one of them, copied word for word (Sec.~\ref{sec:supp_prompts}).
$\pi_{0.5}$ alone receives the task instruction.

\begin{figure*}[t]
\centering
\includegraphics[width=0.7\textwidth]{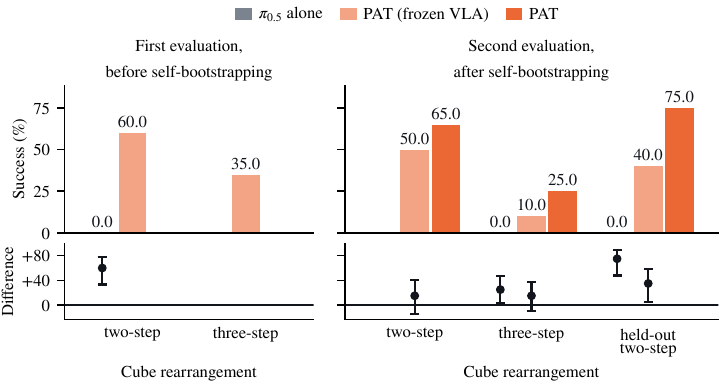}
\caption{\textbf{On the real robot, \method outperforms \method (frozen VLA) on the three tasks of the second evaluation. It significantly outperforms $\pi_{0.5}$ alone on the three-step and held-out two-step tasks.} Success rate (\%) of each system on each task; empty: not run. \emph{Difference}: \method minus each other system on the same task, under that system's bar, in percentage points with its confidence interval; in the first evaluation, \method (frozen VLA) minus $\pi_{0.5}$ alone.}
\label{fig:real_robot}
\end{figure*}

\paragraph{Protocol.}
In the first evaluation, the three-step episodes of \method (frozen VLA) run back to back in one block so that self-bootstrapping can start (Table~\ref{tab:real_robot_order}).
From the first evaluation's two-step and three-step tasks, we keep the episodes of \method (frozen VLA) the operator judged successful.
Cutting and labeling these episodes needs no human annotation: a script splits each episode where the orchestrator moves to the next subgoal and labels each segment with the subgoal the orchestrator gave $\pi_{0.5}$.
From the frozen weights, we fine-tune $\pi_{0.5}$ on batches drawn half from the segments with a pick-and-place and half from the teleoperated episodes those weights were fine-tuned on (Table~\ref{tab:real_robot_training}).
In the second evaluation, we run \method and \method (frozen VLA) in pairs of episodes, one episode of each system per pair.
There, the episodes of $\pi_{0.5}$ alone use the same $\pi_{0.5}$ weights as \method (frozen VLA), and those on the three-step task also use the same server and executor code. With no orchestrator to end the held-out two-step episodes of $\pi_{0.5}$ alone, the operator ends an episode on seeing both steps complete.
Each episode starts from a new layout of the cubes, the box and the plate. We discard and rerun the episodes that start with the gripper closed or from a wrong layout, such as one with a step already done.
In each evaluation, a system runs 20 episodes, not counting the discarded ones, of each task where Figure~\ref{fig:real_robot} shows its bar.
The operator judges success from the final placement, and a protective stop counts as a failure.
From top-camera images five seconds apart, we also count the steps each episode completes: a step is complete once its cube rests on its destination with the gripper open, and counts only if the earlier steps were complete by then. The last step is complete when the operator judges the episode successful.
A pair's two episodes start from different layouts, so we use Fisher's exact test on success counts.

\begin{table}[t]
\centering
\caption{\textbf{Each step of the three real-robot tasks puts one cube on a destination.} The instruction of each task.}
\label{tab:real_robot_protocol}
\footnotesize
\setlength{\tabcolsep}{4pt}
\begin{tabular}{@{}l>{\raggedright\arraybackslash}p{0.68\columnwidth}@{}}
\toprule
 & Instruction \\
\midrule
Two-step & \emph{First put the blue cube on the table, then put the pink cube on the white box} \\
Three-step & \emph{Put the pink cube on the table, then put the blue cube on the white box, then put the pink cube on the plate} \\
Held-out two-step & \emph{First put the pink cube on the white box, then put the blue cube on the plate} \\
\bottomrule
\end{tabular}
\end{table}

\begin{table}[t]
\centering
\caption{\textbf{In the second evaluation, \method and \method (frozen VLA) run in random order with the operator unaware of which system is running.} \emph{Order}: how the evaluation orders the episodes of these systems; \emph{with episodes kept by Qwen3.8-27B}: with $\pi_{0.5}$ fine-tuned on the first evaluation's episodes of \method (frozen VLA) that the zero-shot Qwen3.8-27B judges successful.}
\label{tab:real_robot_order}
\footnotesize
\setlength{\tabcolsep}{4pt}
\begin{tabular}{@{}l>{\raggedright\arraybackslash}p{0.34\columnwidth}>{\raggedright\arraybackslash}p{0.44\columnwidth}@{}}
\toprule
 & Systems & Order \\
\midrule
First & $\pi_{0.5}$ alone, PAT (frozen VLA) & alternating blocks; three-step task in one block \\
Second & PAT (frozen VLA), PAT & random order within pairs of episodes \\
Second & $\pi_{0.5}$ alone & one block per task, after the pairs \\
Third & PAT, PAT with episodes kept by Qwen3.8-27B & random order within pairs of episodes; two-step task only \\
\bottomrule
\end{tabular}
\end{table}

\begin{table}[t]
\centering
\caption{\textbf{On the real robot, self-bootstrapping fine-tunes $\pi_{0.5}$ on segments of the first evaluation's kept episodes of \method (frozen VLA), mixed half and half with the teleoperated episodes.} \emph{Segments}: the parts of the kept episodes that contain a pick-and-place, one per subgoal; \emph{Kept by Qwen3.8-27B}: the episodes the zero-shot Qwen3.8-27B judges successful, on which we fine-tune another $\pi_{0.5}$ with the same recipe.}
\label{tab:real_robot_training}
\footnotesize
\setlength{\tabcolsep}{4pt}
\begin{tabular}{@{}lr@{}}
\toprule
 & Value \\
\midrule
Teleoperated episodes, one step each & 119 \\
Kept episodes, operator's judgment & 19 \\
Segments of these kept episodes & 45 \\
Kept by Qwen3.8-27B & 18 \\
Fine-tuning steps & 15k \\
\bottomrule
\end{tabular}
\end{table}

\begin{figure*}[t]
\centering
\includegraphics[width=\textwidth]{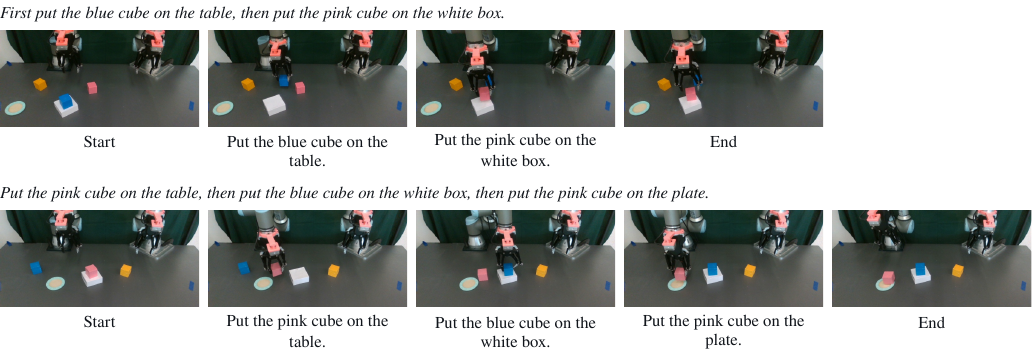}
\caption{\textbf{On the real robot, \method completes each task one pick-and-place step at a time.} One successful episode of \method on each of the two-step and three-step tasks, headed by the task's instruction. Top-camera images: the start, the arm carrying the cube in each step, and the end, with each step's image above the subgoal the orchestrator sent to $\pi_{0.5}$ for that step.}
\label{fig:real_robot_steps}
\end{figure*}

\begin{figure*}[t]
\centering
\includegraphics[width=\textwidth]{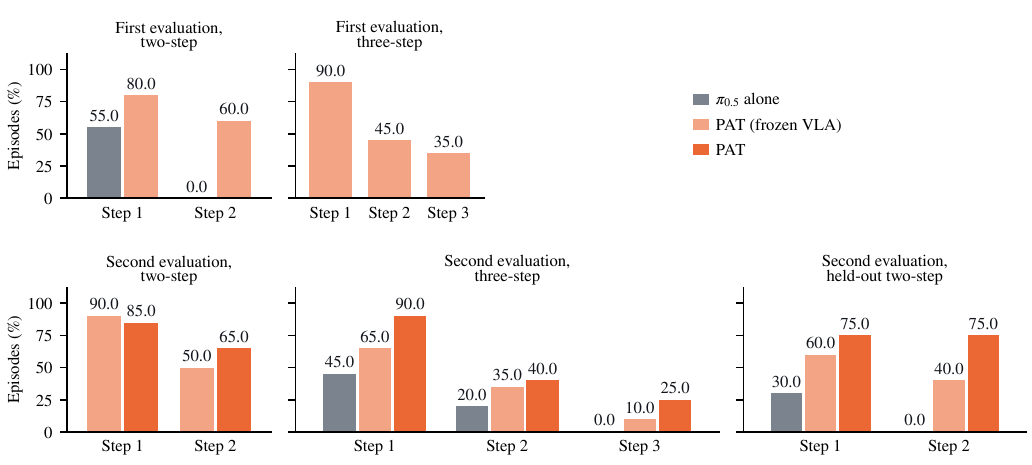}
\caption{\textbf{On the first step of the three-step task, \method performs significantly better than $\pi_{0.5}$ alone.} Share of episodes (\%) that complete every step up to the named one, in the instructed order, by evaluation and task.}
\label{fig:real_robot_progress}
\end{figure*}

\begin{figure*}[t]
\centering
\includegraphics[width=\textwidth]{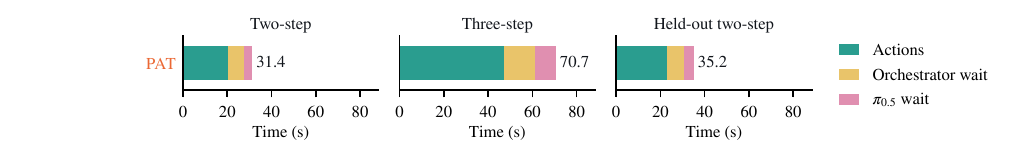}
\caption{\textbf{On the real robot, a successful episode of \method spends most of its time executing actions.} \emph{Time}: mean over \method's successful episodes on the task in the second evaluation, split into executing actions, waiting for the orchestrator's replies, and waiting for $\pi_{0.5}$'s actions; the value at each bar is their sum.}
\label{fig:real_robot_time}
\end{figure*}

\paragraph{Results.}
In the second evaluation, \method significantly outperforms \method (frozen VLA) over the three tasks together (55.0\% against 33.3\%; Figure~\ref{fig:real_robot}) and achieves a higher success rate on each.
In the first two evaluations, every success comes from a system with the orchestrator, and on the second evaluation's held-out two-step task both \method and \method (frozen VLA) significantly outperform $\pi_{0.5}$ alone.

In top-camera recordings, the successful episodes of the two-step and three-step tasks complete each step in the instructed order (Figure~\ref{fig:real_robot_steps} shows one episode of \method on each).
By completed steps in the second evaluation, \method performs better than \method (frozen VLA) on every step of the three-step and held-out two-step tasks, and significantly better than $\pi_{0.5}$ alone on the first step of both (Figure~\ref{fig:real_robot_progress}).
A successful episode of \method spends most of its time executing actions and about a fifth waiting for the orchestrator (Figure~\ref{fig:real_robot_time}).

\paragraph{Selection without the operator's judgment.}
For each subgoal whose cube no later subgoal moves, the zero-shot Qwen3.8-27B receives that subgoal and the top and wrist camera images at an episode's start and end. Its answer $\hat y$ for the episode is a success when every such subgoal's is.
For the episodes of $\pi_{0.5}$ alone, $\hat y$ uses the orchestrator's subgoals for the same task. Against the operator's judgment $y$, $\hat y$ has 94.1\% accuracy, 95.4\% precision and 86.1\% recall on the episodes of the first two evaluations, so the episodes it keeps are almost all true successes.
We fine-tune another $\pi_{0.5}$ with the same recipe on the first-evaluation episodes of \method (frozen VLA) with $\hat y=1$, giving \method with episodes kept by Qwen3.8-27B. In a third evaluation on the two-step task under the second evaluation's protocol (Table~\ref{tab:real_robot_order}), it achieves performance comparable to \method, whose two-step episodes of the second and third evaluations we pool (60.0\% of 20 episodes against 55.0\% of 40).

\end{document}